\documentclass[sigconf,nonacm,screen,10pt]{acmart}

\usepackage{xspace}
\usepackage{subcaption}
\usepackage{tikz}
\usetikzlibrary{arrows.meta,positioning,calc,fit,backgrounds,shapes.geometric,shapes.misc,decorations.pathreplacing,patterns}
\usepackage{pgfplots}
\usepgfplotslibrary{fillbetween,groupplots}
\pgfplotsset{compat=1.18}
\usepackage{array}
\usepackage{colortbl}
\usepackage{booktabs}
\usepackage{multirow}
\usepackage{enumitem}
\usepackage{hyperref}

\newcommand{\sys}{PCBUnit\xspace}
\newcommand{\nosection}[1]{\addvspace{3pt}\noindent\textbf{#1}}

\newcommand{\riskEnd}{24.2}

\newcommand{\riskBenchEnd}{24.2}
\newcommand{\riskListed}{118}
\newcommand{\hrAuditTotal}{45}
\newcommand{\hrAuditTrue}{42}

\newcommand{\hrAuditAbsMax}{7}

\newcommand{\tiersCpuThree}{4.55}
\newcommand{\simbCpu}{25,900}
\newcommand{\simbRatio}{5,710}
\newcommand{\simbAllPct}{21\%}

\definecolor{cPCBUnit}{HTML}{2A78D6}
\definecolor{cBare}{HTML}{EB6834}
\definecolor{cPass}{HTML}{0CA30C}
\definecolor{cUnknown}{HTML}{FAB219}
\definecolor{cFail}{HTML}{D03B3B}
\definecolor{cDC}{HTML}{5B03C5}
\definecolor{cQS}{HTML}{0D9089}
\definecolor{cFW}{HTML}{AB0C94}
\definecolor{cTH}{HTML}{AC82C0}
\definecolor{cInk}{HTML}{0B0B0B}
\definecolor{cInkSoft}{HTML}{52514E}
\definecolor{cGrid}{HTML}{E4E3DF}
\definecolor{cPanel}{HTML}{F4F3F0}

\definecolor{cNavy}{HTML}{1B2F4E}
\colorlet{cNeutral}{cInkSoft}

\pgfplotsset{
  bl/.style={
    axis line style={cNavy,line width=.5pt},
    tick style={cNavy,line width=.4pt},
    tick align=outside,
    every tick label/.append style={font=\scriptsize,text=cNavy},
    label style={font=\scriptsize,text=cNavy},
    title style={font=\scriptsize\bfseries,text=cNavy},
    legend style={font=\scriptsize,draw=none,fill=none},
    grid style={cGrid,line width=.3pt},
    /pgf/number format/1000 sep={,}},
}
\tikzset{
  blbox/.style={draw=cNavy,line width=.5pt,rounded corners=1.5pt,fill=white,font=\scriptsize,align=center,inner sep=2.5pt},
  bldark/.style={draw=cNavy,fill=cNavy,text=white,rounded corners=1.5pt,font=\scriptsize\bfseries,align=center,inner sep=2.5pt},
  blarrow/.style={-{Latex[length=3.5pt,width=3pt]},cNavy,line width=.6pt},
  bltag/.style={font=\scriptsize\itshape,text=cNeutral},
}

\begin{document}

\title[\sys]{Unit Tests for Circuit Boards: Closing the Feedback Loop for AI Hardware Design}

\author{Ruirong Huang}
\authornote{Both authors contributed equally to this research.}
\affiliation{
    \institution{Johns Hopkins University}
    \city{Baltimore}
    \state{Maryland}
    \country{USA}
}
\email{rhuang36@jhu.edu}
\orcid{0009-0001-0120-9418}

\author{Zhe Ou}
\authornotemark[2]
\affiliation{
    \institution{Johns Hopkins University}
    \city{Baltimore}
    \state{Maryland}
    \country{USA}
}
\email{zou6@jhu.edu}
\orcid{0000-0003-2083-6609}

\author{Jienan Chen}
\affiliation{
    \institution{Johns Hopkins University}
    \city{Baltimore}
    \state{Maryland}
    \country{USA}
}
\email{jchen394@jhu.edu}
\orcid{0009-0008-2553-1816}

\author{Zihan Wang}
\affiliation{
    \institution{Abaka AI}
    \city{Mountain View}
    \state{California}
    \country{USA}
}
\email{wzh@abaka.ai}

\author{Renjie Zhao}
\authornote{Corresponding author.}
\affiliation{
    \institution{Johns Hopkins University}
    \city{Baltimore}
    \state{Maryland}
    \country{USA}
}
\email{rjzhao@jhu.edu}
\orcid{0000-0003-2539-8580}

\renewcommand{\shortauthors}{R. Huang, Z. Ou, J. Chen, Z. Wang and R. Zhao}

\keywords{Printed Circuit Board, AI Agent, Design Verification, Circuit Simulation, Bench Testing, Model Context Protocol}

\begin{abstract}
AI agents can design circuit boards, but they have no unit tests to check their own edits. Design-rule checks cover only the fabricator's geometry rules, not the limits in each part's datasheet, so violations of those limits surface weeks later on a built board. We present \sys, a harness that gives circuit boards unit tests. Our key observation is that the test oracle is already written in datasheets and standards. The harness gives each part a cell per physics category, an agent fills in the failure modes and their quoted limits, and each simulated reading carries an error band. What simulation cannot decide becomes safe bench steps. The agent writes each simulation, but the harness computes the error band and grades the reading, so the agent cannot grade its own test. On 15 open-source boards, \sys checked 2.8 times as many parts as a bare agent given the same simulators and datasheets, quoted every limit from the page it cited and took 25 times as many verdicts from validated simulators. Its bench plans would leave 0.1\% of the risk (vs.\ 82\%), with no step that could damage the board. More details can be found at \url{https://hopwinslab.com/project/2027-MobiSys-PCBUnit}.
\end{abstract}

\maketitle

\section{Introduction}
\label{sec:intro}

\begin{figure*}[t]
\centering
\includegraphics[width=\textwidth]{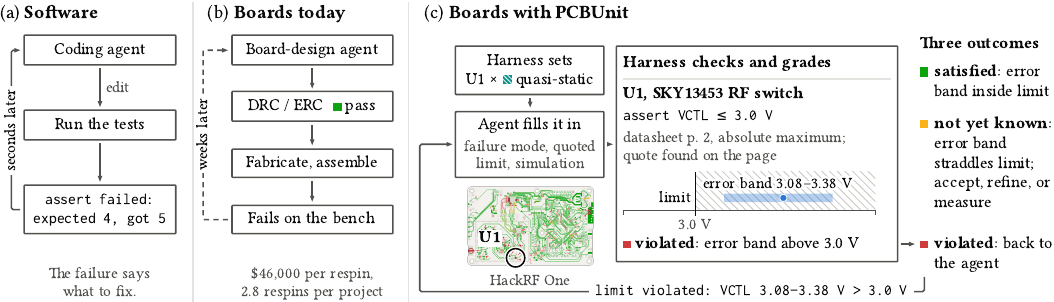}
\caption{A unit-test loop for circuit boards. (a) A coding agent learns in seconds which assertion failed, (b) a board-design agent only weeks later, and (c) in \sys, the harness lays out the cells and grades each failure mode.}
\label{fig:teaser}
\end{figure*}

Printed circuit boards (PCBs) underpin modern electronics, from smartphones and wearables to computers and smart home devices. They also play a central role in mobile and embedded systems research, where successful applications ``typically require custom hardware and special expertise''~\cite{hester2017flicker}. Affordable manufacturing and assembly services have made it easier for researchers, developers, and hobbyists to turn custom PCB designs into physical hardware~\cite{hodges2012newera,hodges2020democratizing}. However, designing functional PCBs remains challenging, requiring expertise in component selection, circuit design, PCB layout, and design verification. AI agents could lower this expertise barrier by helping translate functional requirements into custom board designs. For example, OpenAI and Anthropic have demonstrated agents designing PCBs for a Codex interface device and a speakerphone, respectively, with human involvement in manufacturing and testing~\cite{openai2026engineering,anthropic2026electronics}. Recent MobiSys work generates IoT boards~\cite{luo2026iotgen} and RF hardware~\cite{ma2026autorf} with agents, yet neither checks a whole board against its parts' limits (\S\ref{sec:related}).

These demonstrations leave open whether agents can reliably verify that their designs will function as intended. In our attempts to reproduce several board designs, we found that the agents typically limited verification to design-rule checks (DRC) and electrical-rule checks (ERC). These checks provide feedback on layout geometry and pin connectivity, but do not establish compliance with datasheet operating limits or interface specifications. This limited coverage leaves most design steps in these workflows effectively open-loop with respect to functional behavior. Without additional engineering review, errors can therefore propagate until built boards are tested, potentially weeks later. Such late discovery can lead to costly respins: an industry report cites an average of 2.8 respins per project at approximately \$46,000 per respin~\cite{weglarz2024feedback}. The original Raspberry Pi~4 illustrates how a functional design error can reach production: its two USB-C configuration pins shared one pull-down resistor, causing some chargers with electronically marked cables to withhold power~\cite{ward2019pi4cc}. About half a million had been sold by September 2019~\cite{speed2019pi4register}, and a revised board reached buyers eight months after launch~\cite{speed2020pi4register}.

We believe that what current AI design flows lack is the fast and complete feedback loop behind the success of coding agents. A coding agent changes a line, runs the tests and learns within seconds which assertion failed~\cite{jimenez2024swebench,yang2024sweagent} (Fig.~\ref{fig:teaser}a). A board-design agent learns whether its board works only weeks later, on a built board (Fig.~\ref{fig:teaser}b). In engineering practice, the loop for a board is simulation before fabrication and bench testing after it, and an agent needs the same loop to ground its design decisions in the behavior of the built board. In principle, a coding agent given simulators, datasheets and web access could run this loop on its own. In practice, such a \emph{bare agent}, the Codex command-line client~\cite{openai2026codexcli} with \texttt{gpt-6.2-sol}, checked prominent parts such as integrated circuits on 15 open-source boards, skipped many small ones and rarely took a verdict from a validated simulator.

This paper presents \sys, a harness that gives circuit boards unit tests, so that an agent can check a board the way a coding agent checks code. In software, a \emph{unit test} runs one small piece of code and asserts that its result matches the expected value, and the suite reruns after every change. For a board, a unit test checks one way a part can break a limit, which we call a \emph{failure mode}. The hard part of unit testing is the \emph{oracle}, the source that says what the right answer is~\cite{barr2015oracle}. Our key observation is that \emph{for circuit boards, the oracle is already written down}. Every part ships with a datasheet that states its limits, and interface standards such as USB Type-C~\cite{usb2019typec} fix limits that no single part's datasheet states. A unit test for the Pi~4 would have asserted that each of its two USB-C configuration pins (CC1 and CC2) has its own pull-down. The same written limits judge a simulated reading before fabrication and a bench measurement after it.
Bringing unit tests to boards is hard, however. Unit tests rely on four properties of the digital world that a board lacks: one runner executes every test, values are exact, a run costs milliseconds, and the whole test runs inside the computer. Each missing property poses a challenge (\S\ref{sec:background}).

First, each kind of physics needs its own simulator and its own expert. Power integrity and crosstalk need a circuit simulator on the copper's parasitics, reflections and radiation an electromagnetic field simulator, and hot spots a finite-element heat simulator, each with its own input language, mesh and settings. To make sure no part is skipped, \sys creates a test grid that gives every part one cell per physics category (\S\ref{sec:bg-coverage}) and requires a judgment in every cell (Fig.~\ref{fig:teaser}c): either no credible failure or one or more failure modes. Each failure mode carries a limit and its \emph{quote}, the sentence stating it, copied from a cited page of a datasheet or standard, and the harness accepts it only after finding the quote on that page. A reading counts only if it comes from that category's simulator, which we call a \emph{validated simulator} (\S\ref{sec:design-grid}).

Second, every physical value carries error, from part tolerances, from effects of the built board that no model captures and from the simulator itself, so a reading comes with an \emph{error band}, the range it can take once these errors are included. HackRF One~\cite{gsg2026hackrf}, an open-source software-defined radio, promises at most 3.3\,V on its antenna bias. With no amplifier attached, its simulation reads 3.28\,V, which alone would satisfy the limit, but its error band spans 3.10 to 3.42\,V, so simulation cannot decide whether the limit holds. An error band can lie wholly inside the limit, wholly outside it or straddle it, so a failure mode has three outcomes: satisfied, violated and \emph{not yet known}. To compute the error band, \sys reruns the agent's script itself at a finer setting and at tolerance corners (\S\ref{sec:design-band}).

Third, an accurate full-wave simulation can take hours where a unit test takes milliseconds. A board therefore cannot re-simulate every failure mode after each change and must spend its CPU time where the risk is. To do so, \sys gives every failure mode that is not yet known a risk, its severity weighted by the fraction of its error band beyond the limit (\S\ref{sec:design-risk}). It then suggests work in order of risk per CPU core-hour until the residual risk is acceptable, which depends on what the board is designed for. For example, a prototype may need only its damage-severity failure modes cleared, whereas a product sold for years must also clear those for malfunction and degradation.

Finally, a board design's success can only be determined if the final board works in the physical world. Even after these checks, the sim-to-real gap leaves some failure modes that must be measured at the bench, on a built board with real instruments. There, one wrong step can destroy the board, and knowing which rail to check first and where to place each probe requires experienced engineers. %
For each such failure mode, the agent writes the measurement step: the instrument action, the probe points and the power state. To lower the risk of burning the board, the harness orders these steps into safety phases, so that no step powers the board before the checks that make it safe. To lower the barrier to board testing, it merges steps that share a setup and prints each step as a card that a non-expert or a robot can follow, marking the probe points on a picture of the board with the instrument setting and the error band for its reading (\S\ref{sec:design-plan}).

We implemented \sys in Python as tools that agents reach through the Model Context Protocol (MCP)~\cite{mcp2026spec} (\S\ref{sec:impl}), and evaluated it against a bare agent on 15 open-source boards. \sys checked all 1,440 parts, 2.8 times as many as the bare agent, and decided 95\% of their 5,760 cells, i.e., settled each without a bench measurement. Every limit it quoted appeared on the cited page (vs.\ 64\% for the bare agent), and 407 of its 438 verdicts came from validated simulators (vs.\ 16 of 443). Its bench plans would leave 0.1\% of the risk (vs.\ 82\%) in less than half the person-minutes, with no step that could damage the board (vs.\ 202). Per decided cell, \sys used 39\% of the bare agent's agent-minutes and 53\% of its tokens. On HackRF One, 42 of the 45 violations it reported are real (\S\ref{sec:eval-hackrf}). On four private boards that no model has seen, \sys decided 91\% of the cells. On our 768-part frequency-modulated continuous-wave (FMCW) radar board, it found in simulation a buck converter wiring fault that overheated our built board and that we had bypassed without finding the cause (\S\ref{sec:eval-uwb2}). %

\nosection{Contributions.} This paper makes three contributions.

\begin{itemize}
\item It identifies four properties of the physical world that break the assumptions of unit testing on circuit boards (\S\ref{sec:background}).
\item It presents \sys, a harness with a test grid bound to each category's simulator, error bands with three outcomes, a risk map, and a bench planner (\S\ref{sec:overview}, \S\ref{sec:design}). 
\item It also compares \sys with the bare agent on 15 open-source boards and runs it on our five private boards (\S\ref{sec:eval}).
\end{itemize}

\section{Challenges of Unit-Testing Circuit Boards}
\label{sec:background}

\begin{figure*}[t]
\centering
\input{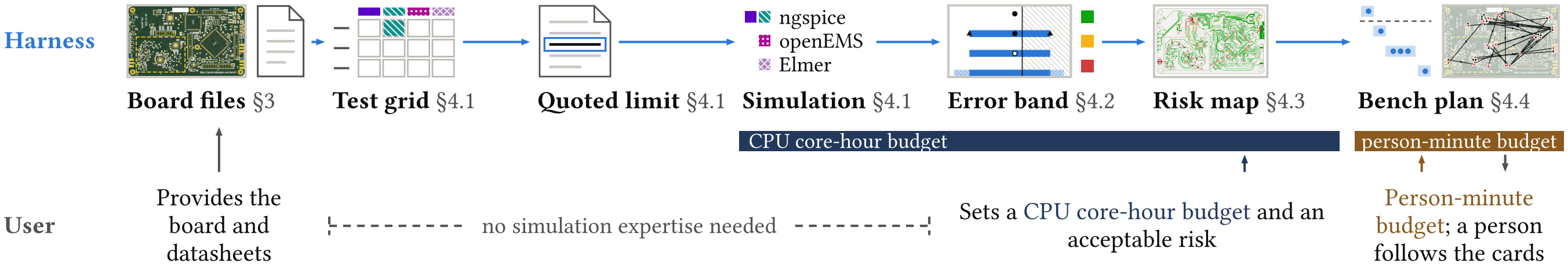}
\caption{Who does what in \sys. The harness (top row) runs every stage from board files to bench plan; the user (bottom row) sets an acceptable risk and the CPU core-hour (navy) and person-minute (brown) budgets, and a person at the bench follows the step cards.}
\label{fig:arch}
\end{figure*}

Bringing the unit-test concept from software engineering to circuit board verification poses four challenges.

\subsection{C1: Each Kind of Physics Needs Its Own Simulator and Its Own Expert}
\label{sec:bg-coverage}

A software project has one test runner that executes every test, whatever the code does, but a board needs four. Its failure modes span four kinds of physics: \emph{DC} (steady voltages, currents, and dissipation), \emph{quasi-static} (power-up, hot-plug, load steps, and crosstalk), \emph{full-wave} (reflections, matching, and radiation), and \emph{thermal} (part temperatures). Each kind needs its own simulator: SPICE for DC and quasi-static, an electromagnetic field simulator for full-wave, and a finite-element heat simulator for thermal. Their inputs have little in common. A SPICE netlist describes components and the nodes between them. A full-wave model describes copper geometry, ports, and boundaries, on a mesh fine enough for the highest frequency. A heat model describes materials, power sources, and the ways heat leaves the board. Each simulator also has its own input language, settings, and pitfalls, so sizing a full-wave mesh or placing its ports takes a different expert from writing a SPICE netlist. Vendors also sell the simulators as separate products: Cadence's Sigrity for signal and power integrity, Clarity for 3D electromagnetics, and Celsius for heat~\cite{cadence2026celsius}, and Ansys's SIwave, HFSS, and Icepak~\cite{ansys2026electronics}.

The \emph{limits} these simulations check, i.e., the bounds such as a maximum voltage that each part and interface must stay within, are spread over the documents of a board's parts and the standards they follow. A single USB Type-C connector already draws on four of them, one per category: the Type-C specification fixes a 5.1\,k$\Omega$ pull-down on each configuration pin (DC)~\cite{usb2019typec}, the input regulator's datasheet bounds how high the supply may ring when a cable is plugged in (quasi-static), the USB~2.0 specification sets a 90\,$\Omega$ differential impedance for the data pair (full-wave)~\cite{usb2000spec}, and the connector's own datasheet rates the current its contacts can carry before they overheat (thermal). No developer writes them into a test file, and collecting them is harder than it looks. They sit in the prose and tables of PDFs, often with conditions such as temperature or operating mode attached, and which of them applies depends on how each part is wired. Someone must read every part's documents for every category, which on HackRF One's 385 parts means 1,540 part-category pairs. Most of these parts are passive and easy to skip, yet a wrong decoupling capacitor, termination resistor, or regulator feedback resistor breaks a board without any rule check noticing.

\subsection{C2: Every Physical Value Carries Error}
\label{sec:bg-approx}

Software computation mostly operates on exact values, so an assertion like \texttt{a == b} holds or fails on every run. On a board, by contrast, no quantity is known exactly. A $\pm$1\% resistor sits anywhere in a 2\% window, a regulator's output is specified to $\pm$1\% or worse, and a ceramic capacitor loses capacitance under DC bias and heat. The physical setup adds effects that no model captures exactly, such as the inductance of the power supply cables, the solder joints, and the spread in laminate properties, and the simulator adds its own numerical error, set by its mesh or time step. 

A failure mode on a board thus has three outcomes. If the reading and its error lie wholly inside the limit, the failure mode is satisfied. If they lie wholly outside, it is violated. If they straddle the limit, it shall be \emph{not yet known} until a finer model or a measurement decides it or the user accepts its risk. Such cases are common. On our evaluated 15 open-source boards, 394 of the 832 failure modes graded with an error band straddled their limit.

\subsection{C3: Accurately Simulating Every Failure Mode Costs Too Much CPU Time}
\label{sec:bg-budget}

A software project can rerun its whole suite after every change because a unit test runs in milliseconds, but simulating a board's circuits and physics is far more computationally expensive. For example, one fine full-wave run on HackRF One's antenna section alone takes 1.2 CPU core-hours. Simulating the 15 open-source boards whole in full wave, driving each net that has copper, other than ground, in turn, would cost at least \simbCpu{} CPU core-hours, or 17 days of a 64-thread server like ours, about as long as it takes to fabricate, assemble, and test the boards. That is \simbRatio{} times the \tiersCpuThree{} CPU core-hours that \sys's simulations used on the same boards (\S\ref{sec:eval-bands}). Therefore, a tester must choose which failure modes to simulate and how finely, which means judging when the risk left over is small enough to stop. Software testing faces the same problem and orders regression tests so that faults surface early, because running all of them ``can require a large amount of effort''~\cite{rothermel2001prioritizing}, and avionics standards ask for broader coverage where a failure is more severe~\cite{hayhurst2001mcdc,faa2017ac20115d}. A board verification has no such ordering yet, although each simulation removes a different amount of risk at a different CPU cost.

\subsection{C4: Some Failure Modes Must Be Measured in the Real World, Which Takes Skill, Time and Care}
\label{sec:bg-bench}

Some behaviors are difficult to capture accurately in practical models and therefore require measurements on fabricated hardware. For example, bench tests can reveal how board parasitics and component variation affect circuit operation, whether crystal drive levels stay within datasheet limits, how hot components become inside an enclosure, and how a supply ramps under firmware control.

Bench work takes skill as well as time. One wrong step on a powered board can destroy it, and a mistake that reaches a built board costs a respin~\cite{weglarz2024feedback}. Each measurement needs the right pad, instrument and setting, and the error band its reading should fall in. Every change of instrument, power state or cabling also costs minutes, just as every probe move costs time in a flying-probe tester~\cite{calabrese2021flying}.

\nosection{Summary.} Unit-testing a board therefore needs four things that no existing tool provides together (\S\ref{sec:related}): finding every part's limits and checking each with its category's simulator (C1), judging each reading with its error (C2), spending CPU time where the risk is (C3), and turning what simulation cannot decide into safe bench steps for non-experts (C4). 

\section{\sys Overview}
\label{sec:overview}
\newcommand{\ImplSimALo}{36}
\newcommand{\ImplSimAHi}{111}
\newcommand{\ImplSimANominal}{76}
\newcommand{\ImplSimALoRaw}{36.19076148411}
\newcommand{\ImplSimAHiRaw}{111.43510183488}
\newcommand{\ImplSimANominalRaw}{76.18931471415}
\newcommand{\ImplSimALimit}{2.5}
\newcommand{\ImplSimALimitRaw}{2.5}
\newcommand{\ImplSimAPage}{2}
\newcommand{\ImplSimASolver}{ngspice}
\newcommand{\ImplSimARuns}{4}
\newcommand{\ImplSimACpu}{7.6}
\newcommand{\ImplSimAVerdict}{violated}
\newcommand{\ImplSimAVerdictColor}{cFail}
\newcommand{\ImplSimAVerdictInk}{white}
\newcommand{\ImplSimBLo}{3.08}
\newcommand{\ImplSimBHi}{3.38}
\newcommand{\ImplSimBNominal}{3.24}
\newcommand{\ImplSimBLoRaw}{3.0797499999999998}
\newcommand{\ImplSimBHiRaw}{3.3806599999999998}
\newcommand{\ImplSimBNominalRaw}{3.244146}
\newcommand{\ImplSimBLimit}{3}
\newcommand{\ImplSimBLimitRaw}{3.0}
\newcommand{\ImplSimBPage}{2}
\newcommand{\ImplSimBSolver}{ngspice}
\newcommand{\ImplSimBRuns}{3}
\newcommand{\ImplSimBCpu}{0.15}
\newcommand{\ImplSimBVerdict}{violated}
\newcommand{\ImplSimBVerdictColor}{cFail}
\newcommand{\ImplSimBVerdictInk}{white}
\newcommand{\ImplSimCLo}{-0.003}
\newcommand{\ImplSimCHi}{0.577}
\newcommand{\ImplSimCNominal}{0.205}
\newcommand{\ImplSimCLoRaw}{-0.0025000000000000022}
\newcommand{\ImplSimCHiRaw}{0.5774999999999999}
\newcommand{\ImplSimCNominalRaw}{0.205}
\newcommand{\ImplSimCLimit}{0.8}
\newcommand{\ImplSimCLimitRaw}{0.8}
\newcommand{\ImplSimCPage}{172}
\newcommand{\ImplSimCSolver}{openEMS}
\newcommand{\ImplSimCRuns}{4}
\newcommand{\ImplSimCCpu}{110.3}
\newcommand{\ImplSimCVerdict}{satisfied}
\newcommand{\ImplSimCVerdictColor}{cPass}
\newcommand{\ImplSimCVerdictInk}{white}
\newcommand{\ImplSimDLo}{59.3}
\newcommand{\ImplSimDHi}{71.5}
\newcommand{\ImplSimDNominal}{64.4}
\newcommand{\ImplSimDLoRaw}{59.34784098778783}
\newcommand{\ImplSimDHiRaw}{71.48445802664023}
\newcommand{\ImplSimDNominalRaw}{64.37684547771771}
\newcommand{\ImplSimDLimit}{70}
\newcommand{\ImplSimDLimitRaw}{70.0}
\newcommand{\ImplSimDPage}{3}
\newcommand{\ImplSimDSolver}{ElmerSolver}
\newcommand{\ImplSimDRuns}{4}
\newcommand{\ImplSimDCpu}{5.5}
\newcommand{\ImplSimDVerdict}{not yet known}
\newcommand{\ImplSimDVerdictColor}{cUnknown}
\newcommand{\ImplSimDVerdictInk}{cInk}
\newcommand{\ImplSimCThroughLo}{70}
\newcommand{\ImplSimCThroughHi}{110}
\newcommand{\ImplSimCExcStart}{0.5387500000000001}
\newcommand{\ImplSimCExcEnd}{0.74375}
\newcommand{\ImplSimCAllowEnd}{1.33875}
\newcommand{\ImplSimDXmin}{60.0}
\newcommand{\ImplSimDXmax}{180.0}
\newcommand{\ImplSimDYmin}{100.0}
\newcommand{\ImplSimDYmax}{175.0}
\newcommand{\ImplSimDCols}{25}
\newcommand{\ImplSimDTmin}{58.983207}
\newcommand{\ImplSimDTmax}{75.201653}
\newcommand{\ImplSimDHot}{110.0,140.0}
\newcommand{\ImplSimDHotT}{75.2}
\newcommand{\ImplSimDMarkUTwentyFour}{126.746,117.0178}
\newcommand{\ImplSimDSite}{126.746,126.0178}
\newcommand{\ImplSimDSiteT}{64.4}

\newcommand{\ImplBoardFull}{60,180,100,175}
\newcommand{\ImplBoardA}{164.488,180.997,118.508,129.507}
\newcommand{\ImplBoardAMarks}{%
\draw[ibtop] (172.666,122.700) -- (172.016,122.050);
\draw[ibtop] (175.475,122.700) -- (172.666,122.700);
\draw[ibpad] (176.850,122.900) -- (175.100,122.900) -- (175.100,122.500) -- (176.850,122.500) -- cycle;
\draw[ibpad] (172.591,122.770) -- (171.441,122.770) -- (171.441,121.330) -- (172.591,121.330) -- cycle;}
\newcommand{\ImplBoardB}{100.499,112.493,164.001,172.008}
\newcommand{\ImplBoardBMarks}{%
\draw[ibtop] (105.682,168.571) -- (106.546,168.571);
\draw[ibtop] (106.551,168.576) -- (107.374,169.400);
\draw[ibtop] (105.682,168.571) -- (105.682,167.588);
\draw[ibtop] (107.374,169.400) -- (110.000,169.400);
\draw[ibtop] (106.546,168.571) -- (106.551,168.576);
\draw[ibbot] (106.332,168.571) -- (107.136,167.767);
\draw[ibbot] (107.136,167.767) -- (109.677,167.767);
\draw[ibbot] (110.757,168.846) -- (109.677,167.767);
\draw[ibbot] (106.332,168.571) -- (105.682,168.571);
\draw[ibbot] (119.354,168.846) -- (110.757,168.846);
\draw[ibpad] (105.682,168.571) circle (.3);
\draw[ibpad] (105.797,167.373) -- (105.797,168.018) -- (105.567,168.018) -- (105.567,167.373) -- cycle;
\draw[ibpart] (104.381,165.909) rectangle (106.485,168.196);}
\newcommand{\ImplBoardC}{164.488,180.997,118.508,129.507}
\newcommand{\ImplBoardCMarks}{%
\draw[ibtop] (175.975,123.350) -- (174.286,123.350);
\draw[ibtop] (171.663,124.113) -- (171.401,124.375);
\draw[ibtop] (167.023,124.699) -- (166.432,124.699);
\draw[ibtop] (174.286,123.350) -- (173.523,124.113);
\draw[ibtop] (167.726,123.996) -- (167.023,124.699);
\draw[ibtop] (173.523,124.113) -- (171.663,124.113);
\draw[ibtop] (170.975,124.375) -- (170.596,123.996);
\draw[ibtop] (166.432,124.699) -- (166.208,124.475);
\draw[ibtop] (170.596,123.996) -- (167.726,123.996);
\draw[ibtop] (171.401,124.375) -- (170.975,124.375);
\draw[ibtop] (175.975,124.000) -- (174.103,124.000);
\draw[ibtop] (170.703,125.375) -- (170.316,125.762);
\draw[ibtop] (171.572,125.375) -- (170.975,125.375);
\draw[ibtop] (170.316,125.762) -- (167.734,125.762);
\draw[ibtop] (167.002,125.029) -- (166.454,125.029);
\draw[ibtop] (171.834,125.637) -- (171.572,125.375);
\draw[ibtop] (166.454,125.029) -- (166.208,125.275);
\draw[ibtop] (174.103,124.000) -- (172.466,125.637);
\draw[ibtop] (170.975,125.375) -- (170.703,125.375);
\draw[ibtop] (167.734,125.762) -- (167.002,125.029);
\draw[ibtop] (172.466,125.637) -- (171.834,125.637);
\draw[ibpad] (176.850,123.550) -- (175.100,123.550) -- (175.100,123.150) -- (176.850,123.150) -- cycle;
\draw[ibpad] (176.850,124.200) -- (175.100,124.200) -- (175.100,123.800) -- (176.850,123.800) -- cycle;}
\newcommand{\ImplBoardD}{110.249,143.241,106.511,128.509}
\newcommand{\ImplBoardDMarks}{%
\draw[ibpart] (118.245,108.517) rectangle (135.247,125.519);
\node[ibsite] at (135.746,117.018) {};
\node[ibsite] at (117.746,117.018) {};
\node[ibsitemax] at (126.746,126.018) {};
\node[ibsite] at (126.746,108.018) {};}

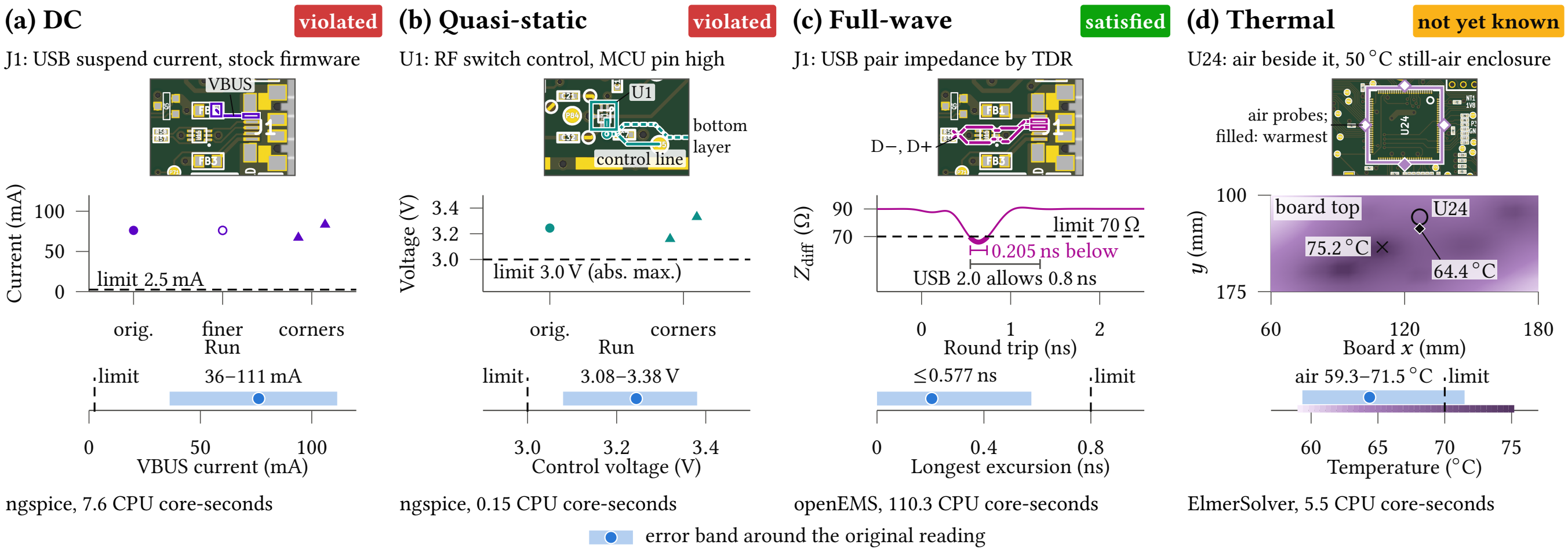
\begin{figure*}[t]
\centering
\def\ispanelw{.242\textwidth}
\pgfplotsset{implsim/.style={
  scale only axis,at={(0,0)},anchor=south west,
  axis line style={cInkSoft,line width=.4pt},tick style={cInkSoft,line width=.3pt},tick align=outside,
  every tick label/.append style={font=\scriptsize,text=cInk},label style={font=\scriptsize,text=cInk},
  xticklabel style={text height=1.5ex,text depth=.25ex},
  every axis x label/.append style={at={(axis description cs:.5,0)},anchor=north,yshift=-.42cm,font=\scriptsize},
  every axis y label/.append style={at={(axis description cs:0,.5)},anchor=south,yshift=.6cm,font=\scriptsize},
  axis x line*=bottom,axis y line*=left,clip=false,/pgf/number format/1000 sep={}},
  implmain/.style={implsim,width=3.05cm,height=1.1cm},
  implstrip/.style={implsim,width=3.05cm,height=.3cm,ymin=0,ymax=1,axis y line=none},
  isruns/.style={scatter,only marks,scatter src=explicit symbolic,mark size=1.3pt,
    scatter/classes={nominal={mark=*,draw=#1,fill=#1},fine={mark=o,draw=#1,fill=white,line width=.5pt},
      corner1={mark=triangle*,mark size=1.6pt,draw=#1,fill=#1},corner2={mark=triangle*,mark size=1.6pt,draw=#1,fill=#1}}}}
\pgfplotsset{colormap={implheat}{rgb255(0cm)=(249,240,253); rgb255(3cm)=(172,130,192); rgb255(10cm)=(82,52,96)}}
\tikzset{
  isband/.style={cPCBUnit,line width=4.5pt,opacity=.35},
  isdot/.style={circle,fill=cPCBUnit,draw=white,line width=.4pt,inner sep=1.4pt},
  islimit/.style={cInk,densely dashed,line width=.6pt},
  isnote/.style={font=\scriptsize,text=cInk,inner sep=1pt},
  isbbmain/.style={},isbbstrip/.style={},
  ibhalo/.style={white,line width=1.7pt,line cap=round},
  ibtop/.style={draw=ibc,line width=.9pt,line cap=round,preaction={draw,ibhalo}},
  ibbot/.style={draw=ibc,line width=.9pt,dash pattern=on 1.6pt off 1.1pt,preaction={draw,ibhalo,dash pattern=on 1.6pt off 1.1pt}},
  ibpad/.style={draw=ibc,line width=.7pt,preaction={draw,white,line width=1.4pt}},
  ibpart/.style={draw=ibc,line width=.8pt,preaction={draw,white,line width=1.6pt}},
  ibsite/.style={diamond,draw=ibc,fill=white,line width=.6pt,minimum size=4.2pt,inner sep=0},
  ibsitemax/.style={diamond,draw=white,fill=ibc,line width=.4pt,minimum size=4.6pt,inner sep=0},
  iblabel/.style={font=\fontsize{6}{7}\selectfont,text=cInk,fill=white,fill opacity=.85,text opacity=1,inner sep=.8pt,rounded corners=.6pt},
  ibleader/.style={cInk,line width=.35pt},
  iscspan/.style={line width=.5pt,{Bar[width=3.2pt]}-{Bar[width=3.2pt]}}}
\def\isparse#1,#2,#3,#4\relax{\def\ibxa{#1}\def\ibxb{#2}\def\ibya{#3}\def\ibyb{#4}}
\newcommand{\ismainbb}{\pgfresetboundingbox\path[use as bounding box] (-.95cm,-.72cm) rectangle (3.27cm,1.22cm);}
\newcommand{\isstripbb}{\pgfresetboundingbox\path[use as bounding box] (-.95cm,-.68cm) rectangle (3.27cm,.6cm);}
\newcommand{\isboardh}{1.1}
\newcommand{\isboard}[4]{\begin{tikzpicture}\colorlet{ibc}{#3}%
  \expandafter\expandafter\expandafter\isparse\csname ImplBoard#1\endcsname\relax
  \pgfmathsetmacro\ibs{\isboardh/(\ibyb-\ibya)}%
  \begin{scope}[x=\ibs cm,y=-\ibs cm]
    \begin{scope}\clip (\ibxa,\ibya) rectangle (\ibxb,\ibyb);
      \node[anchor=north west,inner sep=0] at (\ibxa,\ibya) {\includegraphics[height=\isboardh cm]{figure/impl-sims/board/out/#2}};
      \csname ImplBoard#1Marks\endcsname\end{scope}
    \draw[cInkSoft,line width=.4pt] (\ibxa,\ibya) rectangle (\ibxb,\ibyb);
    #4
    \pgfresetboundingbox\path[use as bounding box] (\ibxa,\ibya) rectangle (\ibxb,\ibyb);
  \end{scope}\end{tikzpicture}}
\newcommand{\isrunpos}[1]{%
  \pgfkeys{/isrunx/.unknown/.code={\expandafter\edef\csname isrunx@\pgfkeyscurrentname\endcsname{##1}}}%
  \pgfqkeys{/isrunx}{#1}}
\newcommand{\isrunx}[1]{\ifcsname isrunx@#1\endcsname\csname isrunx@#1\endcsname\else\ImplSimsRunHasNoXPosition\fi}
\newcommand{\isverdict}[3]{\tikz[baseline=(v.base)]\node[fill=#1,text=#3,font=\scriptsize\bfseries,inner sep=1.5pt,text height=1.6ex,text depth=.35ex,rounded corners=1pt](v){#2};}
\newcommand{\ishead}[4]{\noindent\hbox to\linewidth{\small\textbf{(#1) #2}\hfil\isverdict{\csname ImplSim#3VerdictColor\endcsname}{\csname ImplSim#3Verdict\endcsname}{\csname ImplSim#3VerdictInk\endcsname}}\par
  \noindent\hbox to\linewidth{\scriptsize\strut #4\hfil}\par}
\newcommand{\iscrop}[1]{\vspace{1pt}\noindent\hbox to\linewidth{\hskip2.475cm\hbox to 0pt{\hss#1\hss}\hfil}\par\vspace{2pt}}
\newcommand{\isplot}[1]{\noindent\hbox{#1}\par}
\newcommand{\isfoot}[1]{\vspace{1pt}\noindent{\scriptsize\csname ImplSim#1Solver\endcsname, \csname ImplSim#1Cpu\endcsname{} CPU core-seconds}\par}
\hbox to\textwidth{%
\begin{minipage}[t]{\ispanelw}
\ishead{a}{DC}{A}{J1: USB suspend current, stock firmware}
\iscrop{\isboard{A}{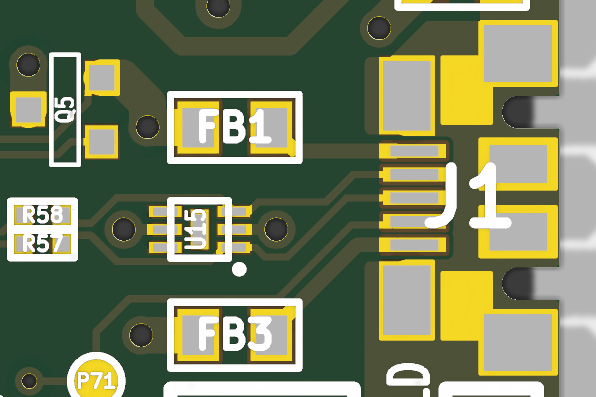}{cDC}{\draw[ibleader] (174.0,122.7) -- (173.6,120.3); \node[iblabel,anchor=south] at (173.6,120.1) {VBUS};}}
\isrunpos{nominal=1,fine=2,corner1=2.85,corner2=3.15}
\isplot{\begin{tikzpicture}
\begin{axis}[implmain,xmin=.5,xmax=3.5,ymin=0,ymax=120,ylabel={Current (mA)},xlabel={Run},
  xtick={1,2,3},xticklabels={orig.,finer,corners},ytick={0,50,100}]
  \addplot[isruns=cDC] table[x expr={\isrunx{\thisrow{label}}},y=value,meta=label,col sep=comma]{figure/impl-sims/data/a.csv};
  \draw[islimit] (axis cs:.5,\ImplSimALimitRaw) -- (axis cs:3.5,\ImplSimALimitRaw);
  \node[isnote,anchor=south west] at (axis cs:.55,\ImplSimALimitRaw) {limit \ImplSimALimit\,mA};
\end{axis}\ismainbb
\end{tikzpicture}}
\isplot{\begin{tikzpicture}
\begin{axis}[implstrip,xmin=0,xmax=120,xtick={0,50,100},xlabel={VBUS current (mA)}]
  \draw[isband] (axis cs:\ImplSimALoRaw,.45) -- (axis cs:\ImplSimAHiRaw,.45);
  \node[isdot] at (axis cs:\ImplSimANominalRaw,.45) {};
  \draw[islimit] (axis cs:\ImplSimALimitRaw,-.05) -- (axis cs:\ImplSimALimitRaw,1.25);
  \node[isnote,anchor=south] at (axis cs:{(\ImplSimALoRaw+\ImplSimAHiRaw)/2},.9) {\ImplSimALo--\ImplSimAHi\,mA};
  \node[isnote,anchor=south west] at (axis cs:\ImplSimALimitRaw,.9) {limit};
\end{axis}\isstripbb
\end{tikzpicture}}
\isfoot{A}
\end{minipage}\hfill
\begin{minipage}[t]{\ispanelw}
\ishead{b}{Quasi-static}{B}{U1: RF switch control, MCU pin high}
\iscrop{\isboard{B}{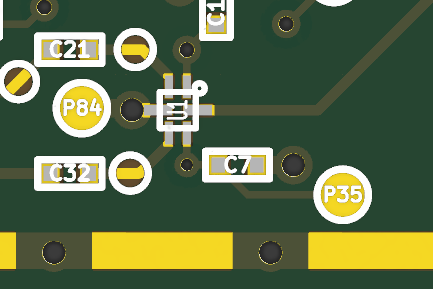}{cQS}{\draw[ibleader] (106.5,165.9) -- (107.6,165.1); \node[iblabel,anchor=west] at (107.5,165.1) {U1}; \node[iblabel,anchor=north east] at (112.3,169.8) {control line}; \node[iblabel,anchor=west,align=left] at (112.6,168.85) {bottom\\ layer};}}
\isrunpos{nominal=1,corner1=1.9,corner2=2.1}
\isplot{\begin{tikzpicture}
\begin{axis}[implmain,xmin=.5,xmax=2.5,ymin=2.75,ymax=3.5,ylabel={Voltage (V)},xlabel={Run},
  xtick={1,2},xticklabels={orig.,corners},ytick={3.0,3.2,3.4},
  yticklabel style={/pgf/number format/fixed,/pgf/number format/precision=1,/pgf/number format/fixed zerofill}]
  \addplot[isruns=cQS] table[x expr={\isrunx{\thisrow{label}}},y=value,meta=label,col sep=comma]{figure/impl-sims/data/b.csv};
  \draw[islimit] (axis cs:.5,\ImplSimBLimitRaw) -- (axis cs:2.5,\ImplSimBLimitRaw);
  \node[isnote,anchor=north west] at (axis cs:.55,\ImplSimBLimitRaw) {limit 3.0\,V (abs.\ max.)};
\end{axis}\ismainbb
\end{tikzpicture}}
\isplot{\begin{tikzpicture}
\begin{axis}[implstrip,xmin=2.9,xmax=3.5,xtick={3.0,3.2,3.4},xlabel={Control voltage (V)},
  xticklabel style={/pgf/number format/fixed,/pgf/number format/precision=1,/pgf/number format/fixed zerofill}]
  \draw[isband] (axis cs:\ImplSimBLoRaw,.45) -- (axis cs:\ImplSimBHiRaw,.45);
  \node[isdot] at (axis cs:\ImplSimBNominalRaw,.45) {};
  \draw[islimit] (axis cs:\ImplSimBLimitRaw,-.05) -- (axis cs:\ImplSimBLimitRaw,1.25);
  \node[isnote,anchor=south] at (axis cs:{(\ImplSimBLoRaw+\ImplSimBHiRaw)/2},.9) {\ImplSimBLo--\ImplSimBHi\,V};
  \node[isnote,anchor=south east] at (axis cs:\ImplSimBLimitRaw,.9) {limit};
\end{axis}\isstripbb
\end{tikzpicture}}
\isfoot{B}
\end{minipage}\hfill
\begin{minipage}[t]{\ispanelw}
\ishead{c}{Full-wave}{C}{J1: USB pair impedance by TDR}
\iscrop{\isboard{C}{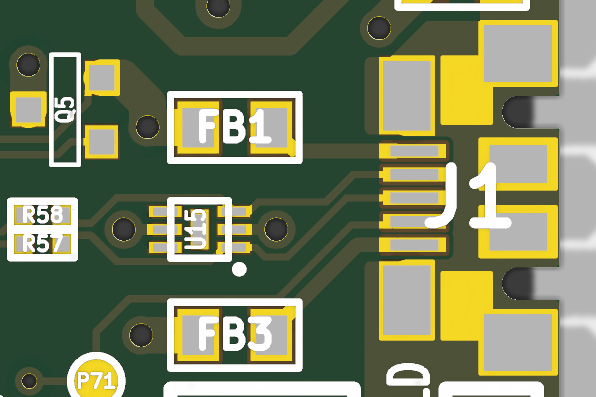}{cFW}{\draw[ibleader] (166.6,125.15) -- (164.2,126.3); \node[iblabel,anchor=east] at (164.2,126.3) {D$-$, D$+$};}}
\isplot{\begin{tikzpicture}
\begin{axis}[implmain,xmin=-.5,xmax=2.5,ymin=30,ymax=100,ylabel={$Z_\mathrm{diff}$ ($\Omega$)},
  xlabel={Round trip (ns)},xtick={0,1,2},ytick={70,90}]
  \addplot[cFW,line width=.6pt] table[x=t_ns,y=z_ohm,col sep=comma]{figure/impl-sims/data/c.csv};
  \addplot[cFW,line width=1.6pt,unbounded coords=jump,y filter/.expression={y<\ImplSimCThroughLo ? y : nan}]
    table[x=t_ns,y=z_ohm,col sep=comma]{figure/impl-sims/data/c.csv};
  \draw[islimit] (axis cs:-.5,\ImplSimCThroughLo) -- (axis cs:2.5,\ImplSimCThroughLo);
  \node[isnote,anchor=south east] at (axis cs:2.5,71) {limit \ImplSimCThroughLo\,$\Omega$};
  \draw[iscspan,cFW] (axis cs:\ImplSimCExcStart,60) -- (axis cs:\ImplSimCExcEnd,60);
  \node[isnote,anchor=west,text=cFW] at (axis cs:\ImplSimCExcEnd,60) {\ImplSimCNominal\,ns below};
  \draw[iscspan,cInkSoft] (axis cs:\ImplSimCExcStart,50) -- (axis cs:\ImplSimCAllowEnd,50);
  \node[isnote,anchor=north] at (axis cs:{(\ImplSimCExcStart+\ImplSimCAllowEnd)/2},48.5) {USB 2.0 allows \ImplSimCLimit\,ns};
\end{axis}\ismainbb
\end{tikzpicture}}
\isplot{\begin{tikzpicture}
\begin{axis}[implstrip,xmin=0,xmax=1,xtick={0,.4,.8},xlabel={Longest excursion (ns)},
  xticklabel style={/pgf/number format/fixed}]
  \draw[isband] (axis cs:0,.45) -- (axis cs:\ImplSimCHiRaw,.45);
  \node[isdot] at (axis cs:\ImplSimCNominalRaw,.45) {};
  \draw[islimit] (axis cs:\ImplSimCLimitRaw,-.05) -- (axis cs:\ImplSimCLimitRaw,1.25);
  \node[isnote,anchor=south] at (axis cs:.29,.9) {$\le$\ImplSimCHi\,ns};
  \node[isnote,anchor=south west] at (axis cs:\ImplSimCLimitRaw,.9) {limit};
\end{axis}\isstripbb
\end{tikzpicture}}
\isfoot{C}
\end{minipage}\hfill
\begin{minipage}[t]{\ispanelw}
\ishead{d}{Thermal}{D}{U24: air beside it, 50\,$^\circ$C still-air enclosure}
\iscrop{\isboard{D}{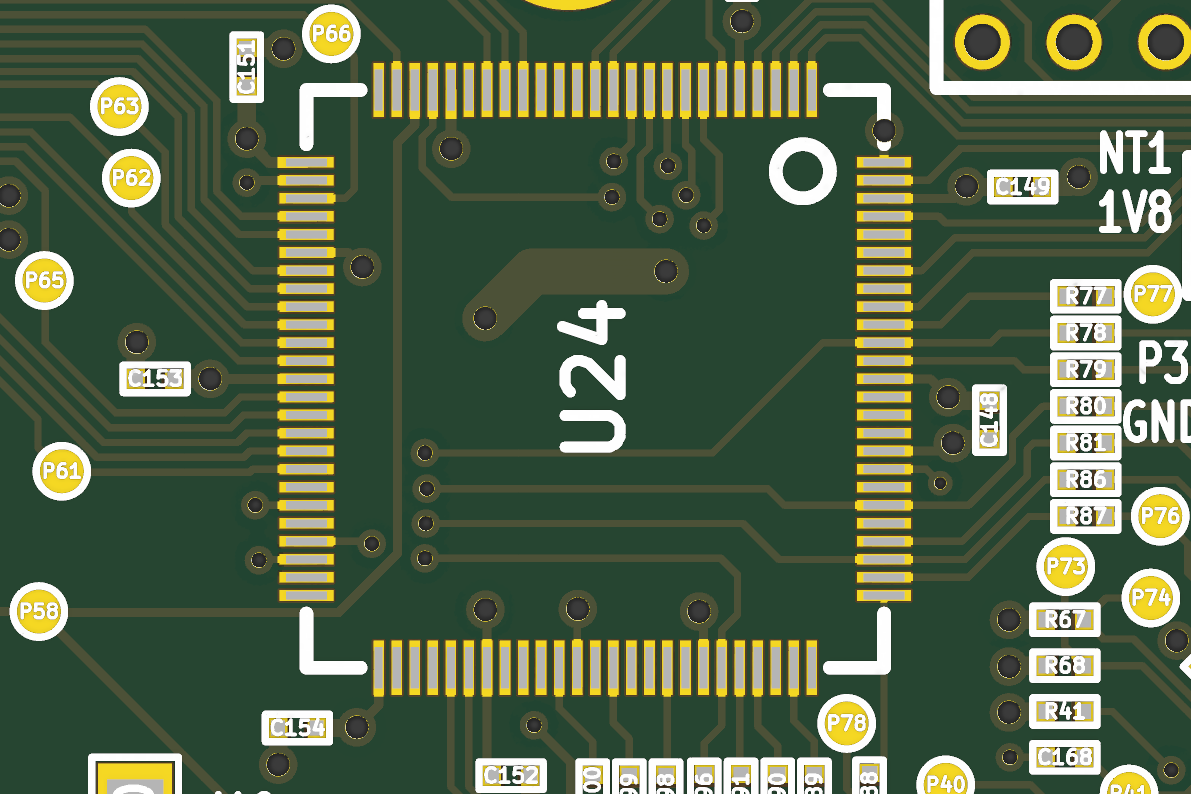}{cTH}{\draw[ibleader] (117.2,117.0) -- (109.9,117.0); \node[iblabel,anchor=east,align=right] at (109.9,117.0) {air probes;\\ filled: warmest};}}
\isplot{\begin{tikzpicture}
\begin{axis}[implmain,xmin=\ImplSimDXmin,xmax=\ImplSimDXmax,ymin=\ImplSimDYmin,ymax=\ImplSimDYmax,
  y dir=reverse,colormap name=implheat,point meta min=\ImplSimDTmin,point meta max=\ImplSimDTmax,
  xlabel={Board $x$ (mm)},ylabel={$y$ (mm)},xtick={60,120,180},ytick={100,175}]
  \addplot[surf,shader=interp,mesh/cols=\ImplSimDCols,point meta=explicit]
    table[x=x_mm,y=y_mm,meta=t_c,col sep=comma]{figure/impl-sims/data/d.csv};
  \node[circle,draw=cInk,line width=.6pt,minimum size=5pt,inner sep=0] at (axis cs:\ImplSimDMarkUTwentyFour) {};
  \node[isnote,anchor=west,fill=white,fill opacity=.8,text opacity=1,inner sep=.5pt] at (axis cs:132,110) {U24};
  \node[diamond,fill=cInk,draw=white,line width=.3pt,minimum size=3.6pt,inner sep=0] (site) at (axis cs:\ImplSimDSite) {};
  \draw[cInk,line width=.4pt] (site) -- (axis cs:136,150);
  \node[isnote,anchor=north west,fill=white,fill opacity=.8,text opacity=1,inner sep=.5pt] at (axis cs:132,150) {\ImplSimDSiteT\,$^\circ$C};
  \node[cInk,font=\scriptsize,inner sep=0] at (axis cs:\ImplSimDHot) {$\times$};
  \node[isnote,anchor=east,fill=white,fill opacity=.8,text opacity=1,inner sep=.5pt] at (axis cs:105,140) {\ImplSimDHotT\,$^\circ$C};
  \node[isnote,anchor=north west,fill=white,fill opacity=.8,text opacity=1,inner sep=.5pt] at (axis cs:61,101) {board top};
\end{axis}\ismainbb
\end{tikzpicture}}
\isplot{\begin{tikzpicture}
\begin{axis}[implstrip,xmin=57,xmax=77,xtick={60,65,70,75},xlabel={Temperature ($^\circ$C)},
  colormap name=implheat,point meta min=\ImplSimDTmin,point meta max=\ImplSimDTmax]
  \addplot[mesh,shader=interp,point meta=x,line width=2.4pt,domain=\ImplSimDTmin:\ImplSimDTmax,samples=40] ({x},.06);
  \draw[isband] (axis cs:\ImplSimDLoRaw,.5) -- (axis cs:\ImplSimDHiRaw,.5);
  \node[isdot] at (axis cs:\ImplSimDNominalRaw,.5) {};
  \draw[islimit] (axis cs:\ImplSimDLimitRaw,-.05) -- (axis cs:\ImplSimDLimitRaw,1.25);
  \node[isnote,anchor=south east] at (axis cs:69.4,.9) {air \ImplSimDLo--\ImplSimDHi\,$^\circ$C};
  \node[isnote,anchor=south west] at (axis cs:\ImplSimDLimitRaw,.9) {limit};
\end{axis}\isstripbb
\end{tikzpicture}}
\isfoot{D}
\end{minipage}}
\par\vspace{2pt}
\begin{tikzpicture}
  \draw[isband] (0,0) -- (.5,0);\node[isdot] at (.25,0) {};
  \node[isnote,anchor=west] at (.6,0) {error band around the original reading};
\end{tikzpicture}
\caption{Four real simulations on HackRF One, one per category, each with the checked piece of the board, the simulator's output and the error band against the quoted limit. In (c), the error band bounds the longest time the USB pair's impedance stays outside 70 to 110\,$\Omega$.}
\label{fig:impl-sims}
\end{figure*}

To address all the challenges, we designed \sys, a harness that wraps one AI agent per simulation category (Fig.~\ref{fig:arch}). The harness takes a KiCad~\cite{kicad2026eda} project, its bill of materials, and the datasheets and standards the product relies on as input. It reads the parts and nets from the layout and lays out the test grid, one cell per part and category (\S\ref{sec:design-grid}). Each agent then fills the cells of its category, writing failure modes with quoted limits and running its simulation scripts in a sandbox. The harness grades each reading with an error band (\S\ref{sec:design-band}), updates the risk map (\S\ref{sec:design-risk}) and charges the CPU core-hours. Failure modes that simulation cannot decide go to the bench planner (\S\ref{sec:design-plan}), which charges person-minutes and prints step cards for a person or a robot.

\section{Design}
\label{sec:design}
\begin{figure}[t]
\centering
\input{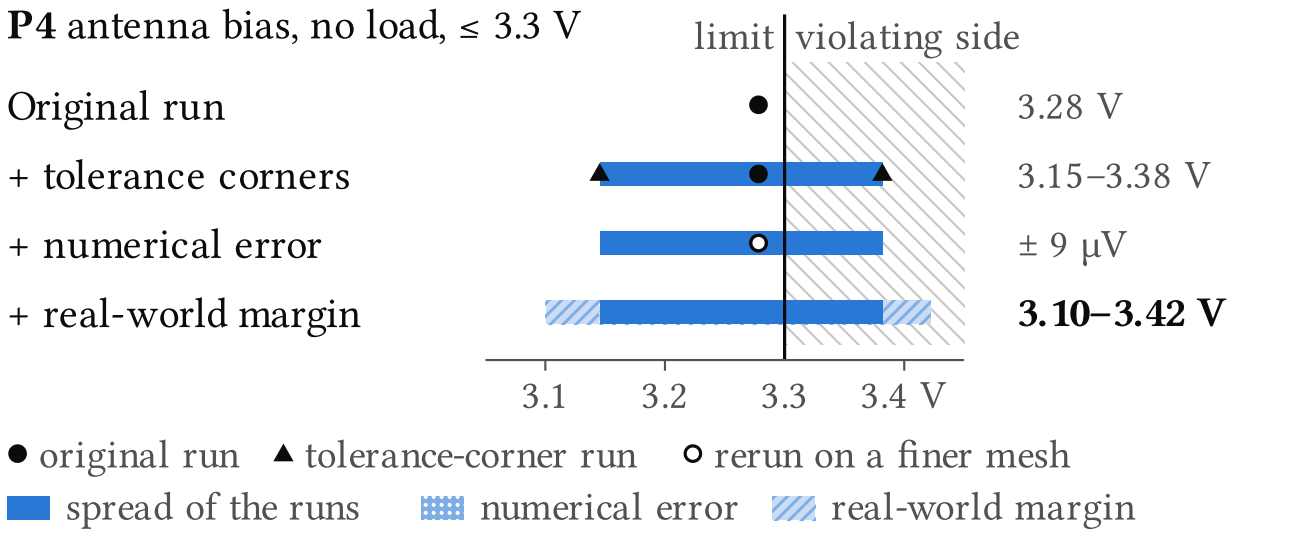}
\caption{The error band for HackRF One's antenna bias P4 with no amplifier attached, which straddles the 3.3\,V limit.}
\label{fig:band}
\end{figure}

\subsection{Test Grid: Every Part in Every Category (C1)}
\label{sec:design-grid}

A board's limits are spread over the documents of its parts, and each kind of physics needs its own simulator and its own expert (\S\ref{sec:bg-coverage}). An agent left to review a board freely skips many of its small parts: on our 15 open-source boards, the bare agent's checks covered all 97 ICs but only 99 of the 488 capacitors (Fig.~\ref{fig:eval-coverage}a). To make sure that no part and no category is skipped, \sys fixes the work before any agent starts. It lays out a test grid from the list of parts, with one cell per part and category, and it binds each category to its own simulator.

\nosection{One cell per part and category.} The harness reads the KiCad project and creates a cell in each of the four categories for every part mounted on the board, skipping those the bill of materials marks as do-not-populate. The agent can neither add nor delete cells, so it cannot drop a part it finds unimportant or add work for parts the board does not have. Connectors count as parts, so a limit from an interface standard lives on its connector.

\nosection{Every cell is judged before any simulation.} For each cell the agent either declares \emph{no credible failure}, with a one-sentence reason that cites the documents it checked, or writes one or more failure modes. Either way, we say the cell is \emph{judged}. A \emph{verdict} comes later and belongs to a failure mode: satisfied or violated. The harness refuses every simulation and bench step in a category until all of its cells are judged, so an agent cannot skip passive parts such as decoupling capacitors to spend its effort on the integrated circuits. Once a cell has a failure mode, the agent cannot change it back to no credible failure, and only logged evidence can lower its risk.

\nosection{Each failure mode quotes its limit.} The limit is the unit test's assertion, so it must come from a document rather than from the agent's memory. A failure mode records its origin (nominal operation, part spread, internal excitation, external condition, power sequencing, etc.), the quantity, the pins, a severity (3 for damage, 2 for malfunction, 1 for degradation) and the limit that serves as its assertion. A failure mode belongs to the part that would fail, and when the cause lies in another part, a stretch of copper or a cable, it enters through the quantity and operating condition. The limit carries a value, a unit, a direction, a kind (absolute maximum rating, guaranteed condition, standard, recommendation or documented product fact) and the document, page and quote. The harness accepts the failure mode only after it finds that sentence on that page of the document and the pins on the part's footprint. From then on the limit is frozen, so the agent cannot move the line to turn a violated limit into a satisfied one.

\nosection{Each category has its own simulator.} A \emph{reading}, the value a simulation reports for a failure mode's quantity, is accepted as evidence only if its run started a simulator of its own category, such as ngspice for DC or openEMS for full-wave (Table~\ref{tab:impl-solvers}); we call these the \emph{validated simulators}. Fig.~\ref{fig:impl-sims} shows one real run per category on HackRF One. We impose this rule because an agent left to itself tends to replace a simulation with a shortcut it writes itself, such as a closed-form formula for a microstrip's impedance or a part's temperature rise. Such a shortcut usually assumes an idealized board, so the result may differ greatly from the real one, and no error band can be put around it.
A cell needs no simulation when datasheet limits and known operating conditions already rule out a failure: a capacitor whose rated voltage exceeds the maximum rail voltage by the required margin, for example, is judged no credible failure.

\subsection{Error Bands: Satisfied, Violated or Not Yet Known (C2)}
\label{sec:design-band}

Since every physical value carries error (\S\ref{sec:bg-approx}), a reading alone cannot say whether a frozen limit holds. For instance, HackRF One powers an external antenna amplifier through a bias path whose documentation promises 3.0 to 3.3\,V at up to 50\,mA. With the amplifier drawing 50\,mA, the simulated error band, i.e., the range the voltage can take once every error is counted, is 2.60 to 2.94\,V, entirely below the 3.0\,V floor, so the failure mode is violated. With no amplifier attached, the simulation reads 3.28\,V, just under the 3.3\,V ceiling, so judged by the reading alone it would be satisfied. Its error band of 3.10 to 3.42\,V, however, straddles the ceiling, so simulation cannot decide (Fig.~\ref{fig:band}). If the agent set the error band or the verdict itself, any mistake it made, such as an error band drawn too narrow, would become a wrong verdict that no record could expose. To keep such errors out of the verdicts, \sys splits the work into two steps: the agent supplies what the error band is computed from, and the harness computes the error band and grades it.

\nosection{The agent writes the simulation.} The agent writes the simulation as a script and runs it. For each failure mode, it also supplies three inputs. First, the parameter that sets numerical accuracy, such as a mesh size or time step, and a finer setting of it, e.g., half the time step. Second, the tolerance corners it considers worst, each a set of parameter values at the ends of their tolerances, with the source that states each tolerance. Third, a margin for effects of the built board that its simulator does not model, such as solder joints or cable inductance, with a one-line reason for its size.

\nosection{The harness grades it.} The harness reruns the script once at the finer setting and once at each corner, and takes the change between the original and the finer reading as the numerical error. The error band spans every reading of the original run and the corners, widened on each side by the numerical error and the real-world margin (Fig.~\ref{fig:band}). The error band then gives one of the three outcomes of \S\ref{sec:bg-approx}, and when it straddles the limit, the margin determines what comes next. If the error band would straddle even without the margin, a finer model, such as a finer mesh or a more detailed part model, can still narrow it, so the agent may refine the model and the harness grades the new runs. If only the margin makes it straddle, no finer model can help, so the failure mode goes to the bench, with the error band as the range its reading should fall in. Until it is refined or measured, the failure mode stays not yet known, with its risk on the map, and the user chooses whether to accept that risk (\S\ref{sec:design-risk}).

\nosection{Verdicts come only from logged runs.} The harness records every run and its readings, never edits or deletes a record, and computes each verdict from these records alone. An agent therefore cannot argue its way to a satisfied verdict, and anyone can recompute a verdict from the records. Reruns are charged to the CPU core-hour budget, but runs with the same parameters are shared, since one run gives readings for many pins.

\subsection{Risk Map: Compute Where the Risk Is (C3)}
\label{sec:design-risk}

\begin{figure}[t]
\centering
\input{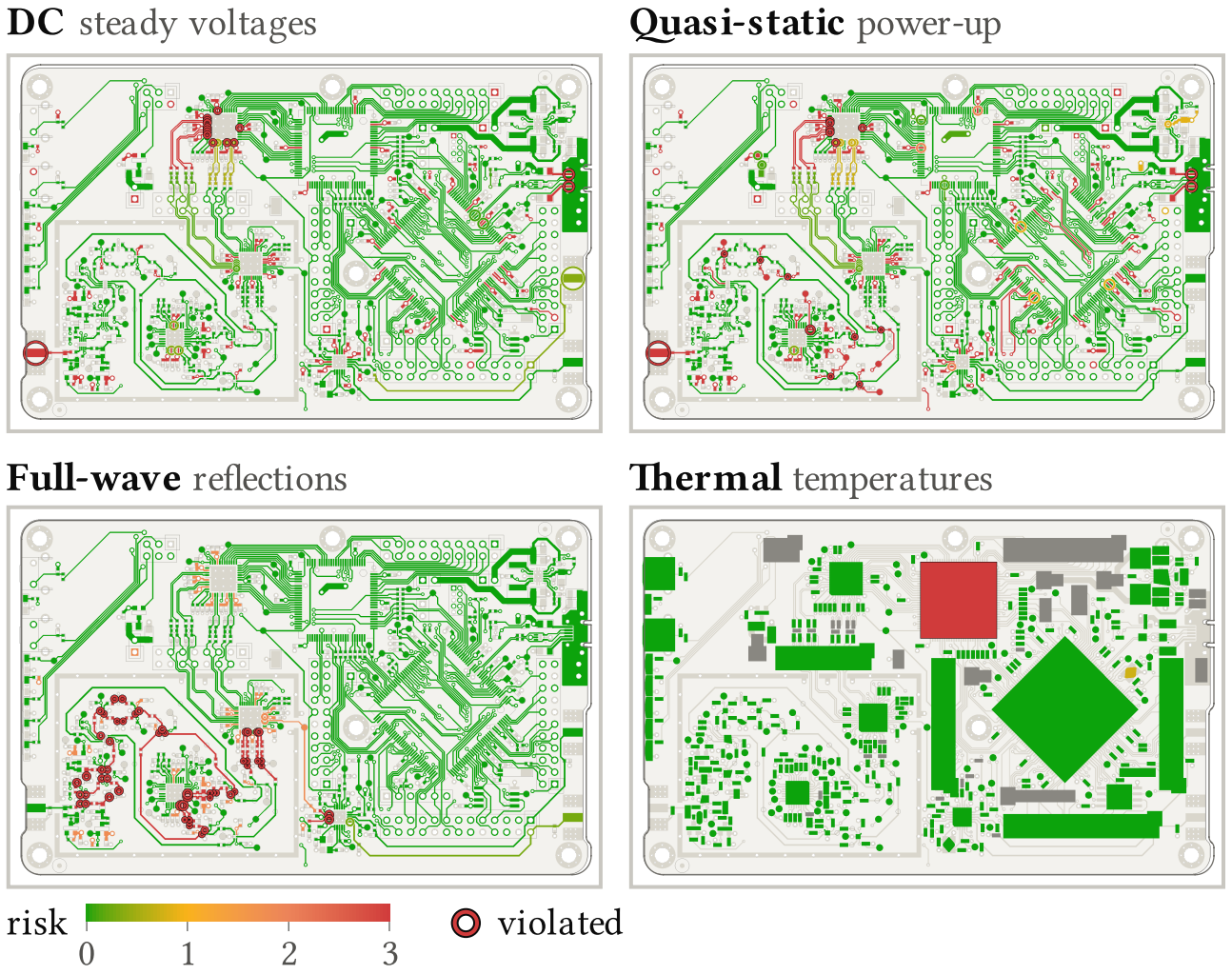}
\caption{Risk maps of HackRF One's top layer after the run, one per category on one scale. Each net's copper (in thermal, each part body) shows its worst not-yet-known failure mode; grey is unscored ground or an unmounted part.}
\label{fig:riskmap}
\end{figure}

\begin{figure}[t]
\centering
\input{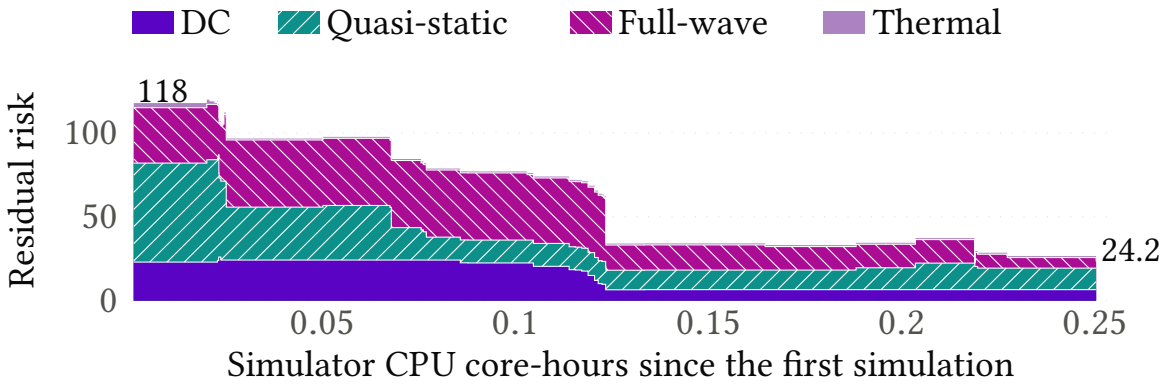}
\caption{Residual risk on HackRF One against simulator CPU core-hours, stacked by category, so the top of the stack is the total. Upward steps mark a failure mode added after simulation began or a finer run that put more of an error band beyond its limit.}
\label{fig:eval-burndown}
\end{figure}

Since accurately simulating every failure mode costs too much CPU time (\S\ref{sec:bg-budget}), \sys must choose which failure mode to simulate next and when to stop. To do so, it gives every not-yet-known failure mode a risk. Before any evidence, the risk equals its severity (3 for damage, 2 for malfunction, 1 for degradation; \S\ref{sec:design-grid}). Once it has an error band, the risk is the severity times the fraction of the error band beyond the limit. One that is satisfied is settled as safe. One that is violated is settled too: it is a known defect, which \sys reports for the designer to fix instead of counting it as risk. The \emph{residual risk}, the sum over the not-yet-known failure modes, thus counts only what is still unknown. We take the sum because each risk is roughly the expected severity of that failure mode's real failures, and expected values add up even when failure modes are correlated. Since the sum can hide one failure mode that may still burn a part, we also report the largest single risk with its part and severity. The harness colors each net's copper by its largest risk, which shows where the board is still unknown (Fig.~\ref{fig:riskmap}); thermal failure modes concern part temperatures, so the thermal map colors part bodies instead.

The harness suggests the next failure mode to check in order of risk per CPU core-hour, using the cost of its latest run or the median of its category. The agent may check a different one instead, and every choice is logged. The user sets an acceptable risk, for example ``clear every damage-severity failure mode'' or ``residual risk below 20'', along with the CPU core-hour and person-minute budgets (Fig.~\ref{fig:arch}). If the user sets none, the run continues until every failure mode is either decided by simulation or assigned a bench step.

Fig.~\ref{fig:eval-burndown} shows such a run on HackRF One, with residual risk stacked by category, so the user sees which categories still hold risk and how much risk further CPU time removes. Most of the drop from \riskListed{} to \riskEnd{} comes in the first half of the CPU time. The \riskEnd{} that remains is the risk of the failure modes sent to the bench (\S\ref{sec:eval-hackrf}).

\subsection{Bench Planner: Safe Steps for a Non-Expert (C4)}
\label{sec:design-plan}

\begin{figure}[t]
\centering
\input{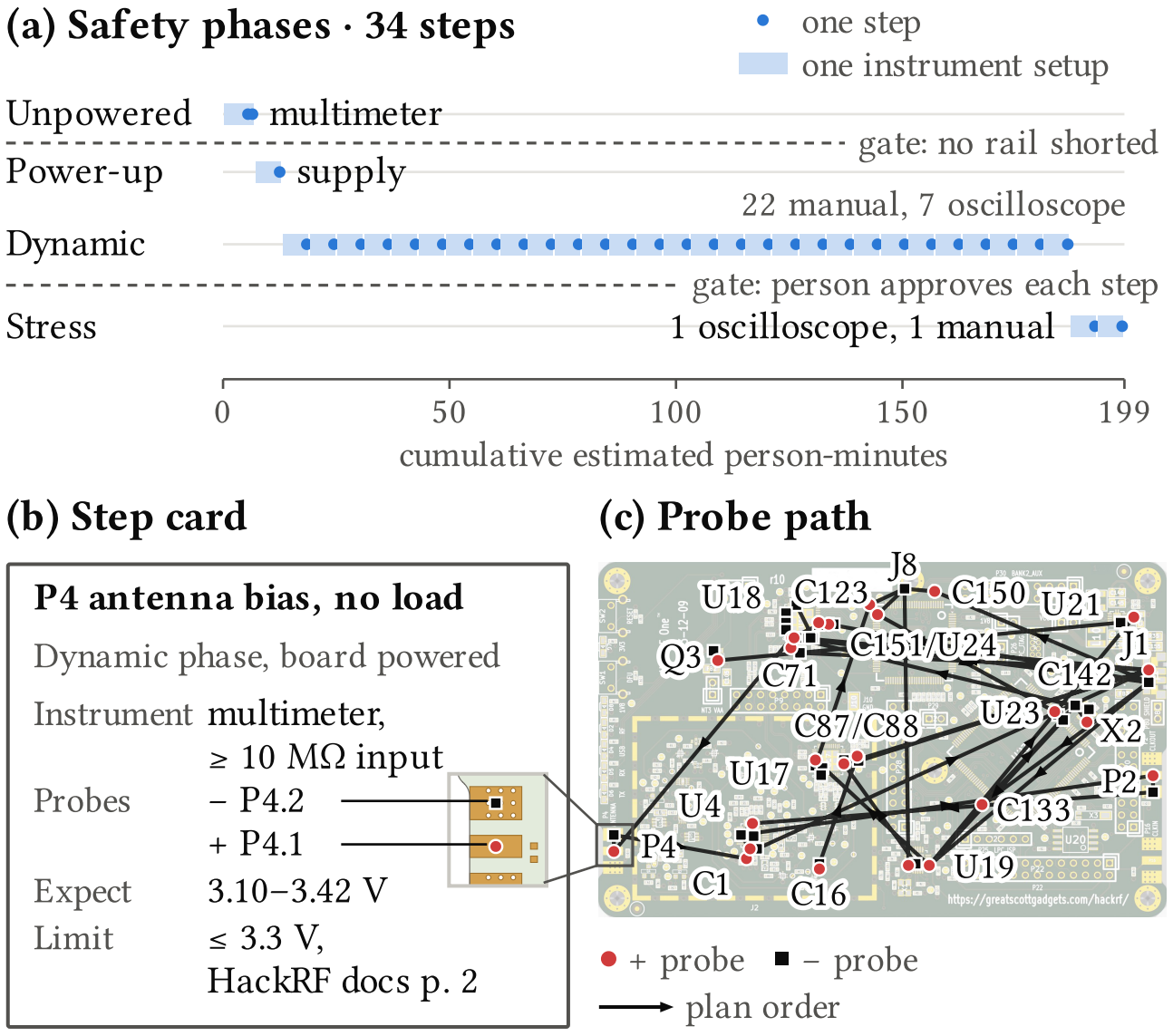}
\caption{HackRF One's bench plan: (a) its 34 steps by safety phase against cumulative estimated person-minutes, (b) the step card of the failure mode in Fig.~\ref{fig:band}, (c) every step's probe points in plan order.}
\label{fig:plan}
\end{figure}

Some failure modes can be decided only on a built board, where one wrong step can destroy it (\S\ref{sec:bg-bench}). To lower the barrier to testing and improve test efficiency, \sys suggests what to measure, in what order and where to probe. A bench plan needs two kinds of decisions. The first is which measurement can settle each failure mode, and it needs engineering knowledge that no fixed rule captures: a crystal's drive level, for example, is a measured current times the crystal's equivalent series resistance (ESR), and a USB bypass capacitor is measured with an LCR meter on an unpowered board. So the agent makes it: for every failure mode sent to the bench, it picks an action from a fixed table of instrument actions and specifies the probe points as part and pin, the power and operating states, the settings, and whether the step stresses the board. The second is how to order the steps safely with few setup changes, which follows fixed rules, so the planner makes it without the agent.

\nosection{Safety is a hard constraint.} One step in the wrong order can destroy the board, for example by powering a rail that is shorted to ground. The planner therefore puts every step into one of seven fixed phases and runs them in order: unpowered, power-up, DC, dynamic, RF, thermal and stress, so that the board is never powered before the checks that show it is safe to power. The first two follow published bring-up guides, which start by measuring ``the resistance from the power rails to ground'' and then power the board from a ``current limited lab power supply''~\cite{harris2023powerup} set ``initially to 0V''~\cite{ti2025slvud74}. A rail is safe to power if its resistance to ground is at least the supply voltage divided by the current limit; a lower resistance points to a short, and such a rail holds back every powered step on the parts it feeds. The power-up phase then raises a current-limited supply from 0\,V. The DC, dynamic, RF and thermal phases follow; each step's instrument action sets its phase. The stress phase comes last: its steps push the board to extremes, such as a hot plug or a cold start, and each runs only after a person confirms it.

\nosection{Fewer setups, fewer steps.} Every change of instrument, power state or cabling costs the person minutes (\S\ref{sec:bg-bench}), so the planner keeps both setups and steps few. Within a phase, the planner puts steps that use the same instrument in the same operating state next to each other, so the person changes the setup only when the instrument or the state changes. Failure modes that need the same action at the same points in the same state share one step. Each point is mapped to the nearest pad on its net that a probe can reach. Steps that share a setup run together, and those that clear more risk per person-minute come first. We estimate one person-minute per step and five per setup change.

\nosection{Step cards and instruments.} Each step becomes a card that lowers the barrier to bench work for experts and non-experts alike (Fig.~\ref{fig:plan}b). It lists the power state, the instrument and its setting, the probes as part and pin, the error band and the limit with its source. The probes are also marked on a board view rendered from the layout. Fig.~\ref{fig:plan}c shows a whole plan for testing HackRF One, with positive probes as red dots and negative ones as black squares. A robot receives the same step as probe coordinates in millimeters. For an instrument with a remote interface, the person only places the probes: \sys sets the instrument, triggers it and records the reading through one interface that an instrument from any vendor joins with a single inventory entry (\S\ref{sec:impl}), which saves time and avoids setting and transcription errors. Each instrument action returns a value with the uncertainty stated in its manual, which for a bench multimeter has the form ``$\pm$(\% of reading + \% of range)''~\cite{keysight34461a}, so a bench reading has an error band too and is graded with the same three outcomes. Each reading can decide failure modes, so the planner then reorders the remaining steps.

\section{Implementation}
\label{sec:impl}

\nosection{Harness.} We implemented \sys in Python. Its core lays out the test grid, checks each quote against its cited page, computes error bands and risk, records every run and determines when to stop. Agents reach it as tools over the MCP~\cite{mcp2026spec}, which let them read and export the board through \texttt{kicad-cli}, read and search the datasheets, judge cells, run and grade simulations, and plan and record bench work. Because every call is recorded, every reported cost and residual risk can be recomputed from these records.

\nosection{Sandbox and simulators.} Each simulation runs an agent-written script in a fresh directory on one server (a 32-core AMD EPYC 9Y95, 251\,GB RAM), with the board exports mounted read-only and with network access. A core count and a deadline bound the whole process tree, and the CPU core-hours charged come from the sandbox's own accounting. The sandbox offers only free simulators and Python. The harness neither wraps nor configures them, because the agent writes the simulator input itself. Each script runs under \texttt{strace}~\cite{strace}, whose trace shows the harness which simulator ran (\S\ref{sec:design-grid}). Table~\ref{tab:impl-solvers} lists the simulators each category accepts.

\begin{table}[t]
\footnotesize
\setlength{\tabcolsep}{4pt}
\begin{minipage}[t]{0.43\columnwidth}
\caption{Simulators provided by category.}
\label{tab:impl-solvers}
\centering
\begin{tabular}{@{}ll@{}}
\toprule
Category & Simulators \\
\midrule
DC & ngspice~\cite{ngspice}, \\
 & Xyce~\cite{xyce} \\
Quasi-static & ngspice, \\
 & Xyce \\
Full-wave & openEMS~\cite{openems}, \\
 & Palace~\cite{palace} \\
Thermal & Elmer~\cite{elmer} \\
\bottomrule
\end{tabular}
\end{minipage}\hfill
\begin{minipage}[t]{0.54\columnwidth}
\caption{Instrument classes by driver.}
\label{tab:impl-instruments}
\centering
\begin{tabular}{@{}l>{\raggedright\arraybackslash}p{0.665\linewidth}@{}}
\toprule
Driver & Classes \\
\midrule
SCPI & Multimeter, LCR meter, supply, oscilloscope, network and spectrum analyzers, signal generator, thermal sensor \\
PyMeasure & Spectrum analyzer \\
UHD & SDR \\
\bottomrule
\end{tabular}
\end{minipage}
\end{table}

\nosection{Agents and LLM usage.} Each category runs its own agent, with its own task text and all its cells, and the four agents run in parallel. Every agent, including the bare agent we compare against (\S\ref{sec:eval-setup}), is the Codex command-line client~\cite{openai2026codexcli} in non-interactive mode with model \texttt{gpt-6.2-sol} at reasoning effort \texttt{xhigh}. \sys's agents and the bare agent run on this server in Docker containers of one Ubuntu image, with the same simulators, board files and datasheets, the same CPU budget and the same web access. The bare agent differs only in having no harness: it gets one task per board and none of the harness tools. Apart from the agents under study, we used AI coding assistants (the Codex command-line client with \texttt{gpt-6.2-sol}, and Anthropic Claude) to write parts of the harness, the analysis scripts and the plotting scripts. The authors specified each part, reviewed the generated code and traced every reported number to the run records.

\nosection{Bench test.} The planner takes the failure modes that are still not yet known and an inventory of the available instruments, and turns them into a plan. For each instrument, the inventory quotes from its manual the actions it can take, its ranges, its input rating and its accuracy. Table~\ref{tab:impl-instruments} lists the instrument classes each driver covers, and Fig.~\ref{fig:impl-bench} shows our FMCW radar board (\S\ref{sec:eval-uwb2}) under test. For an instrument that accepts SCPI~\cite{scpi1999} text commands, the entry quotes the command strings from its programming manual, and the executor sends them over VISA~\cite{ivi2024visa,pyvisa}. Other instruments join through a PyMeasure~\cite{pymeasure} driver, and software-defined radios through UHD~\cite{uhd}.

\def\benchAspect{0.2778}
\def\benchXlaptop{0.1611}\def\benchYlaptop{0.718}
\def\benchXswitch{0.0972}\def\benchYswitch{0.268}
\def\benchXawg{0.3333}\def\benchYawg{0.598}
\def\benchXpsuA{0.3306}\def\benchYpsuA{0.408}
\def\benchXusrp{0.5056}\def\benchYusrp{0.404}
\def\benchXhandheld{0.5361}\def\benchYhandheld{0.208}
\def\benchXscope{0.6806}\def\benchYscope{0.608}
\def\benchXboard{0.7194}\def\benchYboard{0.358}
\def\benchXdmm{0.9}\def\benchYdmm{0.538}
\def\benchXpsuB{0.8972}\def\benchYpsuB{0.338}

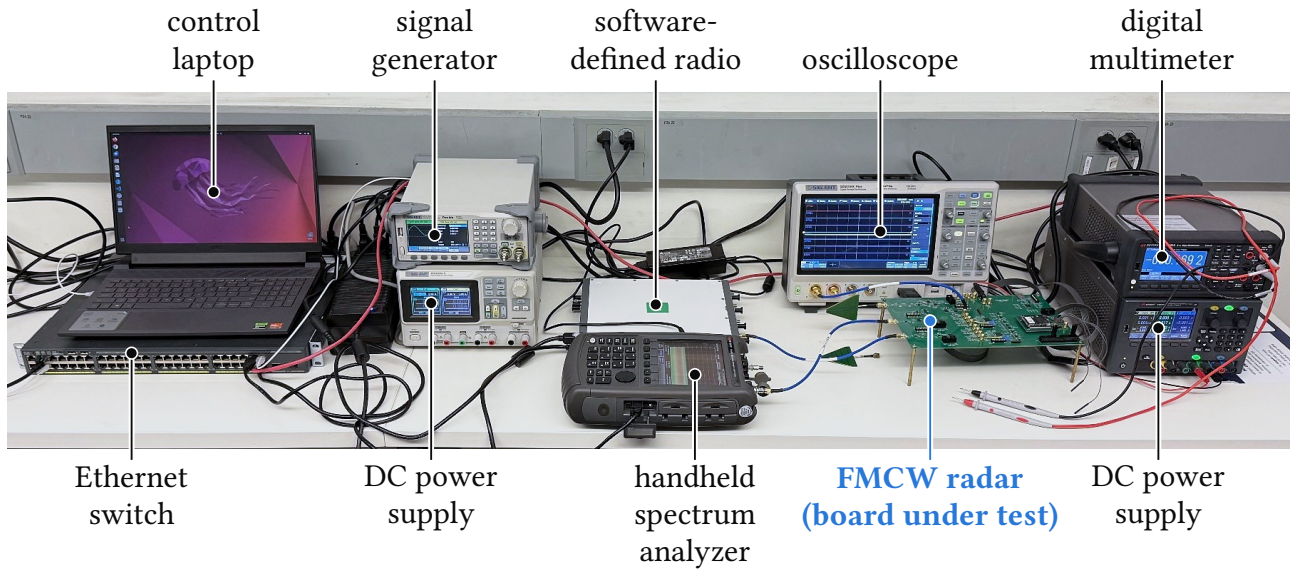
\begin{figure}[t]
\centering
\begin{tikzpicture}
\node[anchor=south west,inner sep=0] (benchimg) at (0,0)
  {\includegraphics[width=\columnwidth]{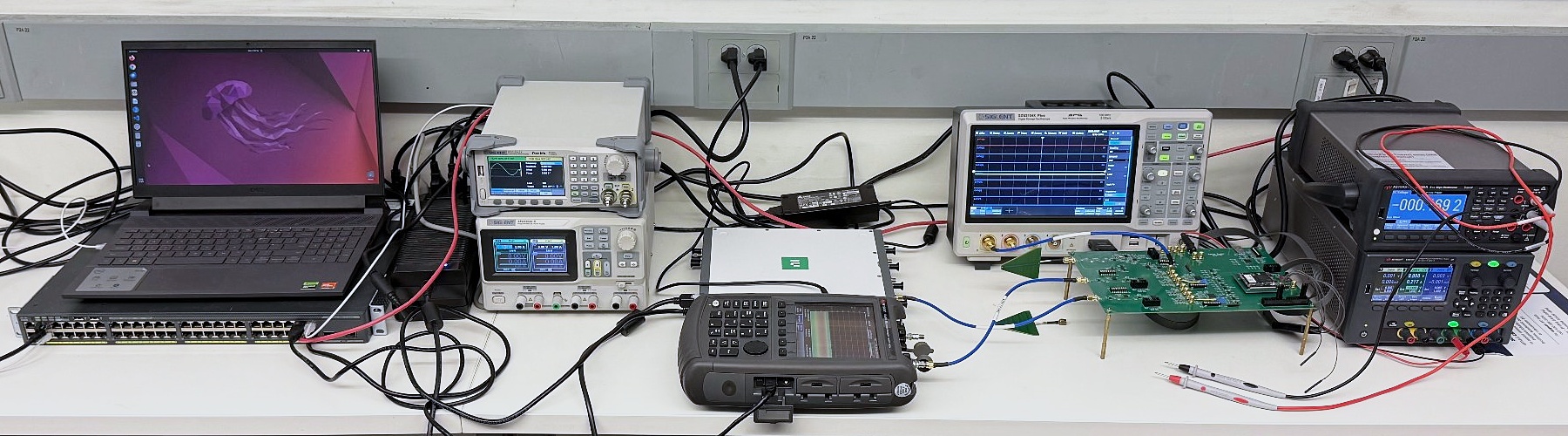}};
\begin{scope}[x={(benchimg.south east)},y={(benchimg.north west)},
  bl/.style={font=\tiny,text=cInk,fill=white,inner sep=.8pt,align=center,text depth=1.2pt},
  bdut/.style={bl,text=cPCBUnit,font=\tiny\bfseries},
  bdot/.style={circle,fill=cInk,draw=white,line width=.3pt,inner sep=0,minimum size=2.2pt},
  blead/.style={cInk,line width=.35pt,preaction={draw=white,line width=1.1pt}}]
\foreach \lab/\an/\ly/\px/\py in {
  {control\\laptop}/south/1.03/\benchXlaptop/\benchYlaptop,
  {signal\\generator}/south/1.03/\benchXawg/\benchYawg,
  {software-\\defined radio}/south/1.03/\benchXusrp/\benchYusrp,
  {oscilloscope}/south/1.03/\benchXscope/\benchYscope,
  {digital\\multimeter}/south/1.03/\benchXdmm/\benchYdmm,
  {Ethernet\\switch}/north/-.03/\benchXswitch/\benchYswitch,
  {DC power\\supply}/north/-.03/\benchXpsuA/\benchYpsuA,
  {handheld\\spectrum\\analyzer}/north/-.03/\benchXhandheld/\benchYhandheld,
  {DC power\\supply}/north/-.03/\benchXpsuB/\benchYpsuB}{
  \draw[blead] (\px,\ly) -- (\px,\py);
  \node[bdot] at (\px,\py) {};
  \node[bl,anchor=\an] at (\px,\ly) {\lab};
}
\draw[blead,cPCBUnit] (\benchXboard,-.03) -- (\benchXboard,\benchYboard);
\node[bdot,fill=cPCBUnit] at (\benchXboard,\benchYboard) {};
\node[bdut,anchor=north] at (\benchXboard,-.03) {FMCW radar\\(board under test)};
\end{scope}
\end{tikzpicture}
\caption{Our FMCW radar board under test on our lab's bench.}
\label{fig:impl-bench}
\end{figure}

\newcommand{\benchMeasSys}{444}
\newcommand{\benchMeasBare}{922}
\newcommand{\benchSafetyBare}{202}
\newcommand{\benchSafetyOrder}{135}
\newcommand{\benchSafetyStress}{2}
\newcommand{\benchSafetyPowerUp}{65}
\newcommand{\benchPmSys}{2,519}
\newcommand{\benchPmBare}{5,477}
\newcommand{\benchRatioZero}{0.46}
\newcommand{\benchRatioTwo}{0.34}
\newcommand{\benchRatioFive}{0.25}
\newcommand{\benchRatioTen}{0.17}
\newcommand{\benchPmSysCynthion}{709}
\newcommand{\benchPmBareCynthion}{450}
\newcommand{\benchMeasSysCynthion}{119}
\newcommand{\benchBenchModesCynthion}{118}
\newcommand{\benchManualCynthion}{113}
\newcommand{\benchManualSetupCynthion}{111}
\newcommand{\benchManualSetup}{351}
\newcommand{\benchSetupSys}{415}
\newcommand{\benchSetupBare}{911}
\newcommand{\benchSetupStateOnly}{18}
\newcommand{\benchOrderPlanner}{2,519}
\newcommand{\benchOrderOriginal}{2,591}
\newcommand{\benchOrderCategory}{2,591}
\newcommand{\benchOrderRisk}{2,571}
\newcommand{\benchOrderOriginalViol}{127}
\newcommand{\benchOrderCategoryViol}{118}
\newcommand{\benchOrderRiskViol}{148}
\newcommand{\effCellsSys}{5,456}
\newcommand{\effCellsBare}{443}
\newcommand{\effCellAgentSys}{0.33}
\newcommand{\effCellAgentBare}{0.83}
\newcommand{\effCellAgentRatio}{0.39}
\newcommand{\effCellTokSys}{207\,k}
\newcommand{\effCellTokBare}{388\,k}
\newcommand{\effCellTokRatio}{0.53}
\newcommand{\effCellWaitSys}{0.11}
\newcommand{\effCellWaitBare}{0.83}
\newcommand{\effCellWaitRatio}{0.13}
\newcommand{\effCellCpuSys}{1.38}
\newcommand{\effCellCpuBare}{0.39}
\newcommand{\effCellCpuRatio}{3.5}

\section{Evaluation}
\label{sec:eval}

We first compare \sys with a bare agent on 15 open-source boards including HackRF One, then run \sys on our private boards, and finally study two boards in depth: HackRF One, where we check every reported violation against datasheets and netlist, and our FMCW radar board.

\subsection{Setup}
\label{sec:eval-setup}

\nosection{Boards.} We use 15 open-source KiCad boards with public datasheets: three USB tools (Amalthea~\cite{gsg2026amalthea}, Cynthion~\cite{gsg2026cynthion} and an RP2040 logic analyzer~\cite{blackpancakes2026logic}), three microcontroller boards (a minimal RP2040 board~\cite{gilligan2023rp2040}, RP-Uno~\cite{khera2023rpuno} and pico-ice~\cite{tinyvision2025picoice}), three audio and camera boards (USB2Speakon~\cite{rainbowlabs2025usb2speakon}, Combadge~\cite{pippadi2024combadge} and OV9281~\cite{antmicro2025ov9281}), two sensor boards (a robot sensor board~\cite{sidstuff2024robot} and a Qwiic ADC breakout~\cite{sparkfun2026ads1219}) and four power and RF boards (a USB-C power adapter~\cite{antmicro2025usbc}, a TPS5430 buck converter~\cite{m4a1x2022tps5430}, a VCO~\cite{solisynth2026vco} and HackRF One~\cite{gsg2026hackrf}). The 15 boards hold 1,440 parts, from 28 to 385 per board. \sys and the bare agent received the same KiCad files, netlist and datasheets, with identifying strings replaced by neutral text on every board except HackRF One.

\nosection{Bare agent.} The bare agent differs from \sys only in having no harness (\S\ref{sec:impl}). It runs as one agent per board, asked to find every problem, to give each limit with its source, and to write a bench plan that says what to measure, where, with which instrument, under which conditions and what reading passes. Appendix~\ref{app:prompts} gives both prompts.

\subsection{Coverage and Evidence}
\label{sec:eval-boards}

\begin{figure}[t]
\centering
\input{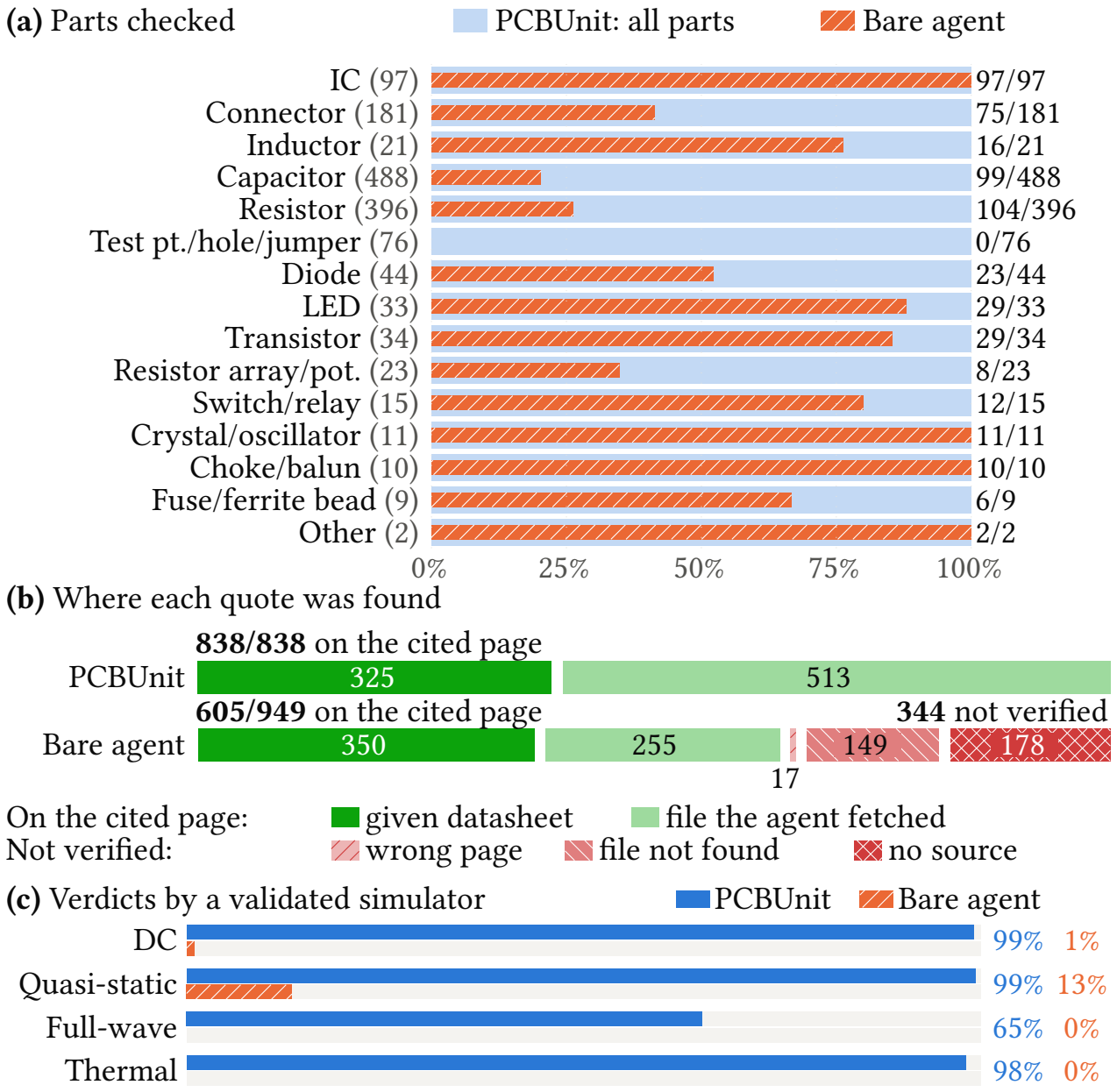}
\caption{Coverage, quotes and simulators on the 15 boards: (a)~share of parts checked by class (part count in parentheses), (b)~where each quote was found, (c)~share of verdicts from validated simulators, per category.}
\label{fig:eval-coverage}
\end{figure}

\sys checked all 1,440 parts in every category, while the bare agent checked the chips and skipped many small parts (Fig.~\ref{fig:eval-coverage}a). The bare agent's checks covered all 97 ICs but only 99 of the 488 capacitors and none of the 76 test points and jumpers. On Cynthion, for example, the 6.3\,V input capacitor C6 can reach 5.9 to 6.7\,V when a USB-PD charger moves from 5 to 20\,V, but the bare agent does not check C6 and no rule check can flag it. \sys decided \effCellsSys{} of the 5,760 cells (95\%); each of the other 304 holds a failure mode that only a measurement can decide, so it went to the bench.

Every limit \sys quoted can be checked, while more than a third of the bare agent's cannot (Fig.~\ref{fig:eval-coverage}b). All 838 of \sys's quotes were on the cited page, against 605 of the bare agent's 949. Of its other 344, 178 cite no source, 149 cite a file that cannot be found and 17 quote the wrong page. Conversely, \sys refuses any quote it cannot verify.

\sys computed 407 of its 438 verdicts with a validated simulator, and the bare agent 16 of its 443 (Fig.~\ref{fig:eval-coverage}c). The bare agent used hand formulas, which assume an ideal board and so miss the copper drop and the heat from neighboring parts. None of its 45 checks of a supply voltage at a part computed the drop along the copper, against 29 of \sys's 30. Most of \sys's other 31 verdicts check firmware arithmetic, such as a tuner's frequency range, which no simulator models.

\subsection{Error Bands and Residual Risk}
\label{sec:eval-bands}
\newcommand{\flowGraded}{832}
\newcommand{\flowDecided}{438}
\newcommand{\flowFirst}{427}
\newcommand{\flowRefined}{11}
\newcommand{\flowStraddle}{394}
\newcommand{\flowStraddleFirst}{389}
\newcommand{\flowBecame}{5}
\newcommand{\flowMidFail}{227}
\newcommand{\flowMidPass}{167}
\newcommand{\flowNotChecked}{515}
\newcommand{\flowUnnamed}{120}
\newcommand{\flowMeasure}{108}
\newcommand{\flowAgree}{140}
\newcommand{\flowContra}{4}
\newcommand{\flowBothDecided}{7}
\newcommand{\flowVerdict}{57}
\newcommand{\flowVerdictPass}{23}
\newcommand{\flowVerdictFail}{34}
\newcommand{\flowVerdictAlsoMeasure}{9}
\newcommand{\tiersBoards}{15}
\newcommand{\tiersModes}{838}
\newcommand{\tiersStartDamage}{618}
\newcommand{\tiersStartMal}{584}
\newcommand{\tiersStartDeg}{340}
\newcommand{\tiersStartAll}{1,542}
\newcommand{\tiersStartOther}{924}
\newcommand{\tiersCpuOne}{1.77}
\newcommand{\tiersCpuTwo}{3.03}
\newcommand{\tiersPmOne}{838}
\newcommand{\tiersPmTwo}{1,598}
\newcommand{\tiersPmThree}{2,519}
\newcommand{\tiersDamageLeft}{191}
\newcommand{\tiersDamageLeftPct}{31\%}
\newcommand{\tiersMalLeft}{139}
\newcommand{\tiersMalLeftPct}{24\%}
\newcommand{\tiersDegLeft}{98}
\newcommand{\tiersDegLeftPct}{29\%}
\newcommand{\tiersAllPctOne}{72\%}
\newcommand{\tiersAllPctOneM}{59.9\%}
\newcommand{\tiersAllPctThree}{27.7\%}
\newcommand{\tiersMaxSys}{2.97}
\newcommand{\tiersBareCleared}{140}
\newcommand{\tiersBareAllPctChecks}{83.6\%}
\newcommand{\tiersBareSteps}{922}
\newcommand{\tiersBareDecidableSteps}{54}
\newcommand{\tiersBarePlanModes}{11}
\newcommand{\tiersBareDamagePct}{84\%}
\newcommand{\tiersBareMalPct}{78\%}
\newcommand{\tiersBareDegPct}{84\%}
\newcommand{\tiersBareAllPct}{82\%}
\newcommand{\tiersBarePm}{5,477}
\newcommand{\tiersBarePmRatio}{2.2}
\newcommand{\tiersMaxBare}{3.00}
\newcommand{\tiersBareMaxCount}{174}
\newcommand{\tiersCynStart}{232}
\newcommand{\tiersCynSysCovered}{92}
\newcommand{\tiersCynBareLeft}{223}
\newcommand{\tiersDamagePctM}{0.0\%}
\newcommand{\tiersAllPctTwoM}{22.1\%}
\newcommand{\tiersAllPctThreeM}{0.1\%}
\newcommand{\tiersHeldModes}{2}
\newcommand{\aTwoPm}{13,736}
\newcommand{\aTwoMeas}{2,416}
\newcommand{\aTwoSafety}{965}
\newcommand{\aTwoDecidable}{530}
\newcommand{\aTwoCovered}{172}
\newcommand{\aTwoPct}{77\%}
\newcommand{\aTwoDamagePct}{83\%}
\newcommand{\aTwoMalPct}{62\%}
\newcommand{\aTwoDegPct}{93\%}
\newcommand{\aTwoNoAction}{68\%}
\newcommand{\aTwoNoPoints}{28\%}
\newcommand{\aTwoNoCriterion}{46\%}
\newcommand{\aTwoQuoteOnPage}{58\%}
\newcommand{\tiersBareCpu}{0.174}
\newcommand{\tiersLedgerCpu}{7.32}

\begin{figure*}[th]
\centering
\input{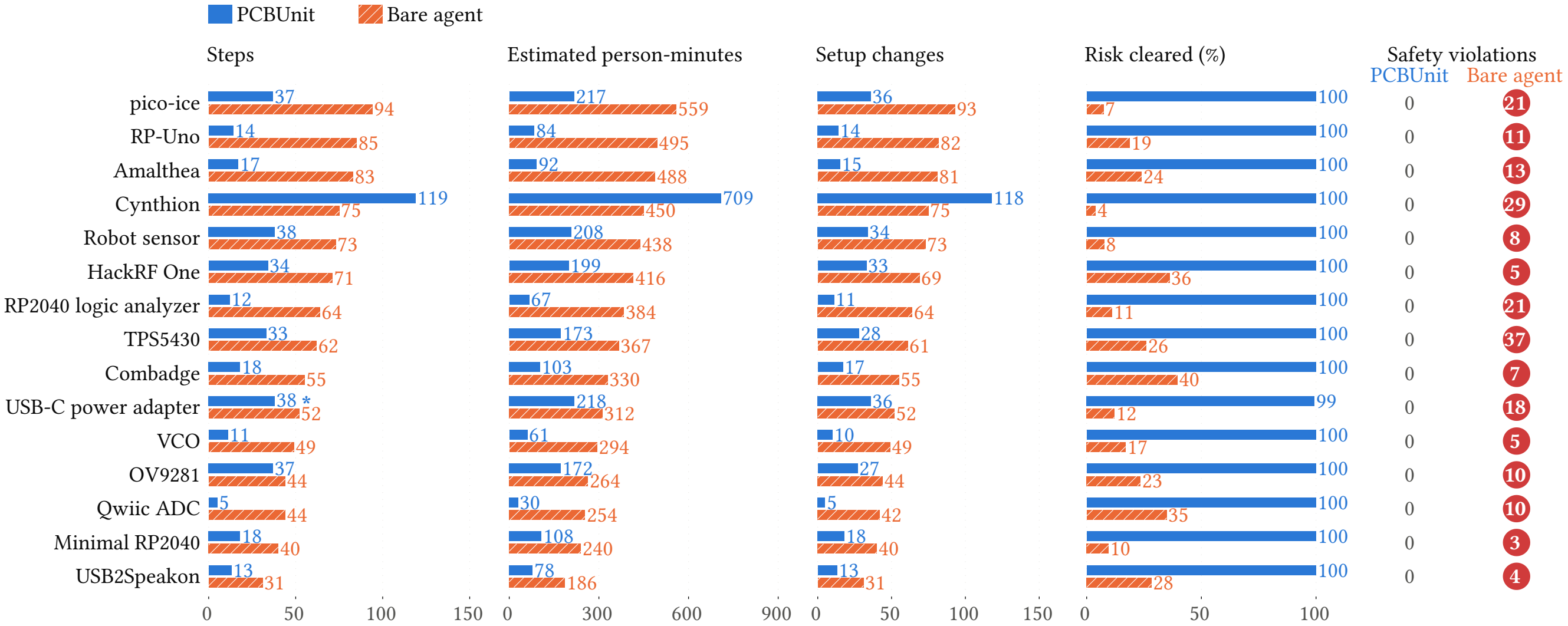}
\caption{Bench plans on the 15 boards, \sys's plan above the bare agent's in each row. Risk cleared is the share of each board's starting risk that the checks and measured plan clear; *:~\tiersHeldModes{} failure modes held back, as their captures exceed the oscilloscope's 12\,V full-bandwidth rating.}
\label{fig:eval-bench}
\end{figure*}

\begin{table}[t]
\caption{What each side did with the \flowGraded{} failure modes graded with an error band on the \tiersBoards{} open-source boards.}
\label{tab:eval-bands}
\centering
\scriptsize
\setlength{\tabcolsep}{4pt}
\begin{tabular}{@{}lrr@{}}
\toprule
 & \sys & Bare agent \\
\midrule
\multicolumn{3}{@{}l}{\emph{Error band on one side of the limit (\flowDecided)}} \\
\quad Takes the error band's verdict & \textbf{\flowDecided} & \flowAgree \\
\quad Contradicts the error band & 0 & \the\numexpr\flowContra+\flowBothDecided\relax \\
\quad Says to measure & 0 & 36 \\
\quad Not checked & 0 & 251 \\
\addlinespace
\multicolumn{3}{@{}l}{\emph{Error band straddles the limit (\flowStraddle)}} \\
\quad Sends to the bench & \textbf{\flowStraddle} & 72 \\
\quad Verdict the error band cannot back & 0 & \the\numexpr\flowVerdict+1\relax \\
\quad Not checked & 0 & 264 \\
\midrule
\textbf{Outcome the error band supports} & \textbf{\flowGraded{} (100\%)} & \the\numexpr\flowAgree+72\relax{} (25\%) \\
\bottomrule
\end{tabular}
\end{table}

\begin{figure}[t]
\centering
\resizebox{\columnwidth}{!}{\input{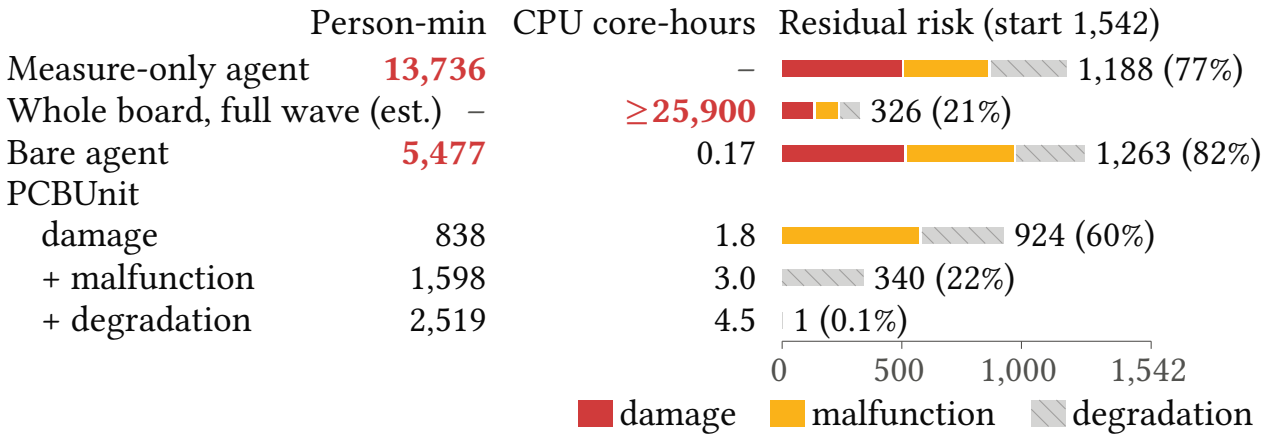}}
\caption{Residual risk and its cost on the \tiersBoards{} boards; \sys's rows add the damage, malfunction and degradation failure modes in turn.}
\label{fig:eval-tiers}
\end{figure}

\sys gives a verdict only where the error band decides, while the bare agent passes failure modes that the error band cannot back (Table~\ref{tab:eval-bands}). \sys took the error band's verdict on all \flowDecided{} failure modes whose error band lies on one side of the limit and sent the other \flowStraddle{} to the bench, whereas only 25\% of the bare agent's outcomes are ones the error band supports. On USB2Speakon, for example, the bare agent passed the codec's junction temperature from an estimate of 105\,\textdegree C, but its error band is 134 to 164\,\textdegree C, across the 150\,\textdegree C limit. %

\sys's bench plan leaves \tiersAllPctThreeM{} of the risk after \tiersPmThree{} person-minutes, against \tiersBareAllPct{} after \tiersBarePm{} for the bare agent, if each step decides the failure mode it measures (Fig.~\ref{fig:eval-tiers}). Only \tiersBareDecidableSteps{} of the bare agent's \tiersBareSteps{} steps specify an instrument, probe points and a pass criterion. What it skips can destroy parts: on the TPS5430 board it never checked that the reverse-polarity MOSFET Q1, rated for 30\,V, must block 36\,V when the input is reversed. \sys clears every damage-severity failure mode in \tiersPmOne{} person-minutes, and the \tiersAllPctThreeM{} it leaves is the \tiersHeldModes{} held-back failure modes (Fig.~\ref{fig:eval-bench}).

Measuring or simulating everything leaves more risk at a far higher cost. Asked to measure each board fully (the measure-only agent in Fig.~\ref{fig:eval-tiers}), the bare agent would still leave \aTwoPct{} of the risk after \aTwoPm{} person-minutes. Simulating each whole board in full wave would cost the \simbCpu{} CPU core-hours of \S\ref{sec:bg-budget} and still leave \simbAllPct{}, in failure modes that only a measurement can decide.

\subsection{Bench Plans}
\label{sec:eval-bench}

\sys's plans are half the size of the bare agent's and carry no safety violation (Fig.~\ref{fig:eval-bench}). They hold \benchMeasSys{} steps and \benchPmSys{} person-minutes against \benchMeasBare{} and \benchPmBare{}. The bare agent's \benchSafetyBare{} safety violations are mostly ordering errors (\benchSafetyOrder{}), such as a stress step before the ordinary powered steps, and power-ups without a current limit (\benchSafetyPowerUp{}). \sys's fixed safety phases prevent these: in the agents' order, or sorted by category or risk, the same steps would carry \benchOrderCategoryViol{} to \benchOrderRiskViol{} violations. Only on Cynthion is \sys's plan larger, because it covers every failure mode sent to the bench there.

The estimate charges nothing for setting an instrument and recording a reading, which \sys's executor does over VISA. If that takes $t$ minutes by hand, \sys's person-minutes fall from \benchRatioZero{} to \benchRatioFive{} times the bare agent's for $0\le t\le 5$.

\subsection{Private Boards' Bench Test}
\label{sec:eval-lab}
\begin{table}[t]
\caption{\sys on our five private boards. Failure modes are counted as violated/satisfied/sent to the bench, person-minutes the planner's estimate, and Unsafe the safety violations in the bench plan.}
\label{tab:eval-lab}
\centering
\scriptsize
\setlength{\tabcolsep}{2.4pt}
\begin{tabular}{@{}lrrrrrrr@{}}
\toprule
Board & Parts & \shortstack[r]{Cells\\decided} & \shortstack[r]{Failure\\modes\\V/S/B} & \shortstack[r]{CPU\\core-hours} & Steps & \shortstack[r]{Person-\\minutes} & Unsafe \\
\midrule
UWB & 85 & 321/340 & 50/5/22 & 0.55 & 16 & 86 & 0 \\
PLL clock & 95 & 332/380 & 27/2/60 & 1.04 & 67 & 273 & 0 \\
Mixer & 29 & 111/116 & 17/1/7 & 0.47 & 11 & 72 & 0 \\
Env.\ detector & 41 & 144/164 & 24/3/20 & 0.35 & 24 & 150 & 0 \\
FMCW radar & 768 & 3,015/3,072 & 58/5/61 & 0.38 & 79 & 465 & 0 \\
\bottomrule

\end{tabular}
\end{table}

\def\labXa{0.0075}
\def\labXb{0.1887}
\def\labXc{0.4718}
\def\labXd{0.7226}
\def\labBarX{0.8390}\def\labBarY{0.1745}
\def\labTenMM{0.0372}
\def\labAspect{0.2867}

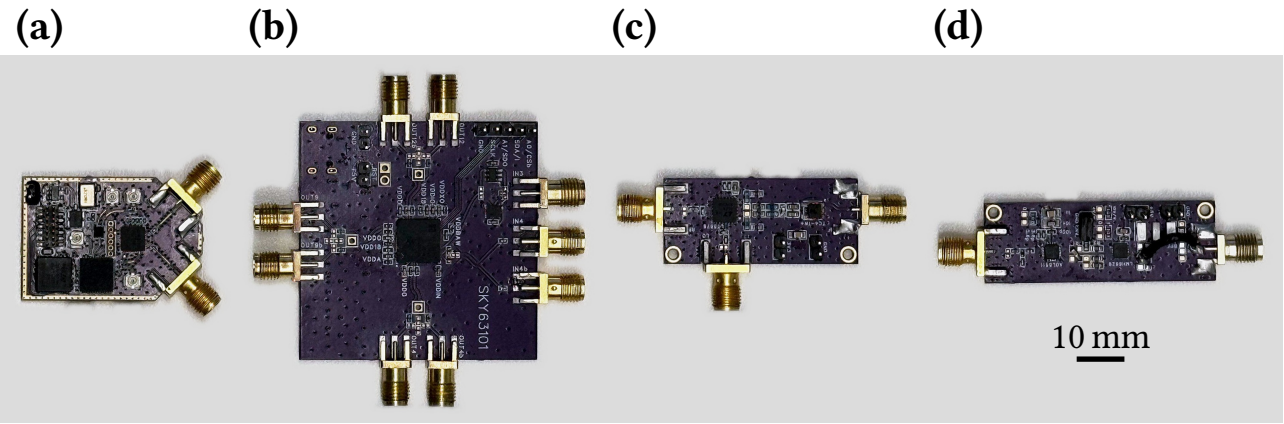
\begin{figure}[t]
\centering
\begin{tikzpicture}
\node[anchor=south west,inner sep=0] (labimg) at (0,0)
  {\includegraphics[width=\columnwidth]{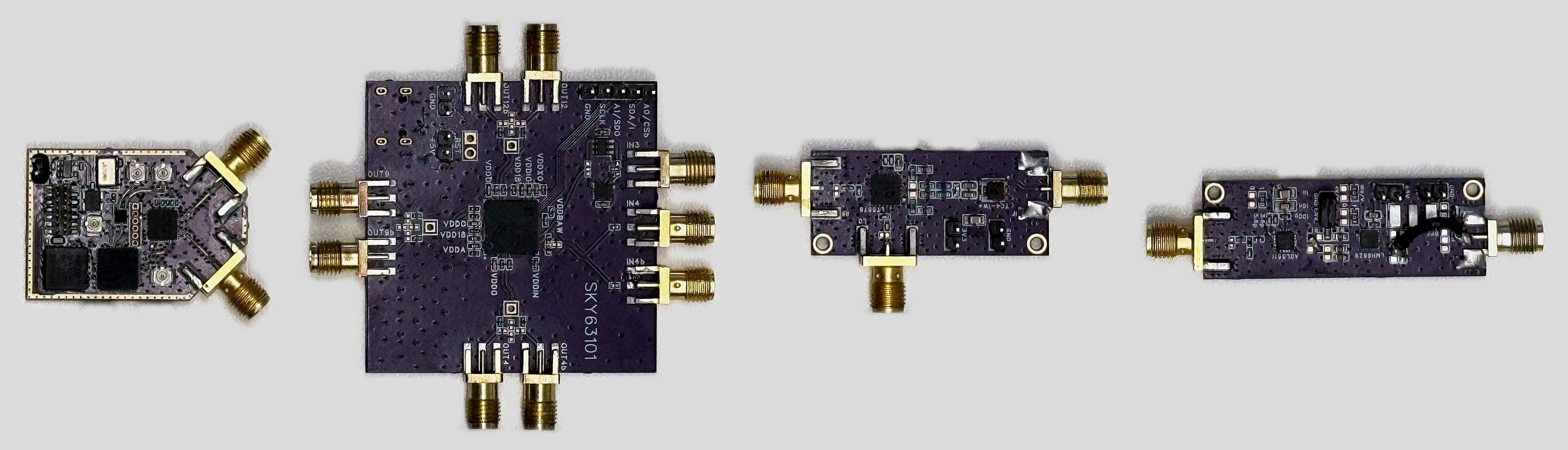}};
\begin{scope}[x={(labimg.south east)},y={(labimg.north west)},
  lablbl/.style={font=\footnotesize\bfseries,text=black,inner sep=1pt,anchor=south west}]
\node[lablbl] at (\labXa,1) {(a)};
\node[lablbl] at (\labXb,1) {(b)};
\node[lablbl] at (\labXc,1) {(c)};
\node[lablbl] at (\labXd,1) {(d)};
\draw[black,line width=1pt] (\labBarX,\labBarY) -- ++(\labTenMM,0)
  node[midway,above=1.5pt,font=\scriptsize,text=black,inner sep=0pt] {10\,mm};
\end{scope}
\end{tikzpicture}
\caption{Four of our five private boards (Table~\ref{tab:eval-lab}): (a)~UWB with a microcontroller and an FPGA, (b)~PLL clock, (c)~mixer, (d)~envelope detector.}
\label{fig:lab-boards}
\end{figure}

\begin{figure}[t]
\centering
\input{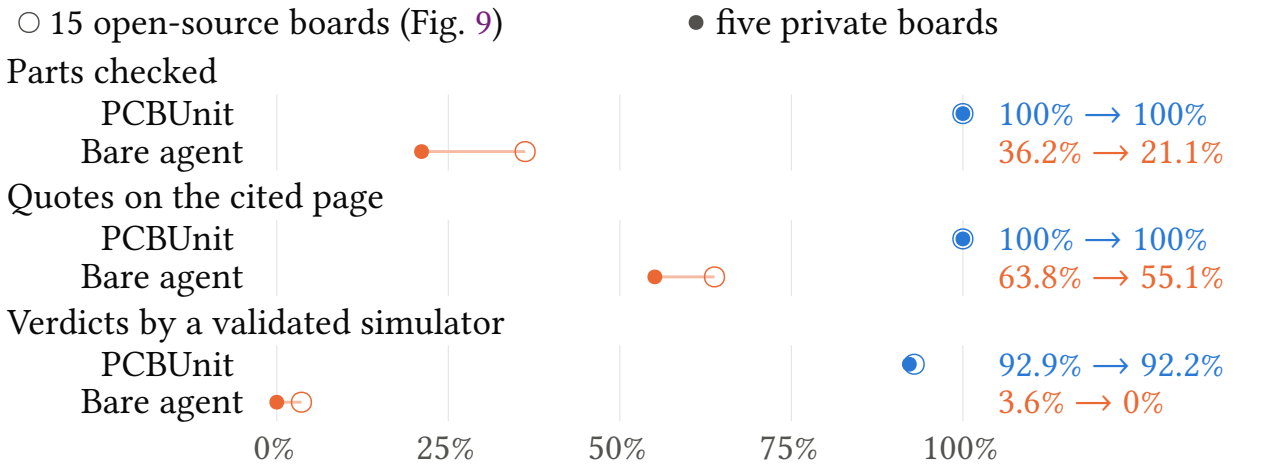}
\caption{\sys and the bare agent on the 15 open-source boards (hollow rings) and on our five private boards (filled dots).}
\label{fig:eval-lab-compare}
\end{figure}

\sys's evidence holds on boards that no model has seen, while the bare agent's weakens (Fig.~\ref{fig:eval-lab-compare}). To rule out a model recalling known bugs, we also ran both on four private boards built for wireless sensing (Fig.~\ref{fig:lab-boards}) and on our FMCW radar board (\S\ref{sec:eval-uwb2}). \sys again checked every part and quoted every limit from the cited page. The bare agent checked 21.1\% of the parts, against 36.2\% on the open-source boards, and none of its 173 verdicts came from validated simulators.

\subsection{Agent and CPU Cost}
\label{sec:eval-cost}

\begin{figure}[t]
\centering
\input{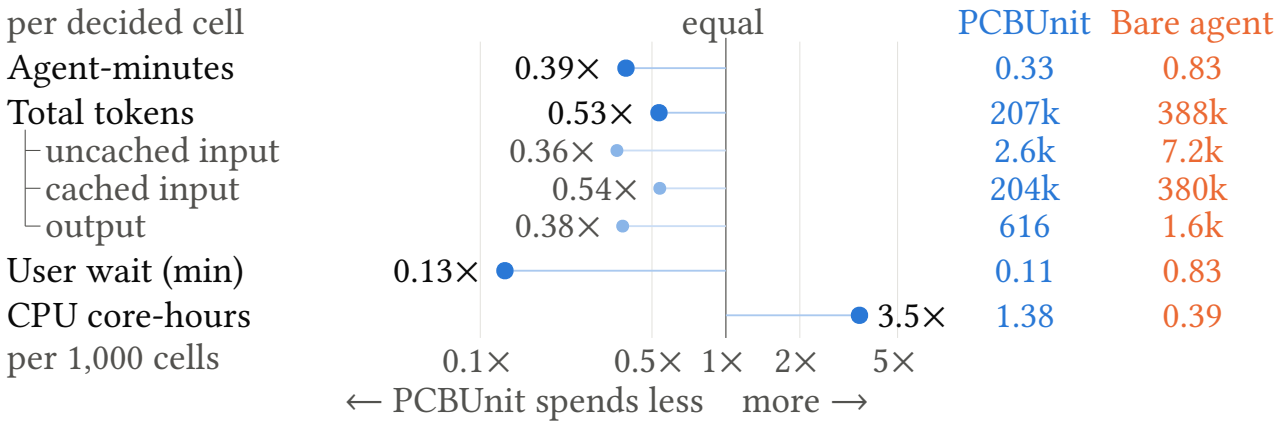}
\caption{Cost per decided cell, \sys divided by the bare agent, on the 15 open-source boards; wait is each board's slowest agent. Total tokens = uncached input + cached input + output.}
\label{fig:eval-cost}
\end{figure}

\sys spent fewer agent-minutes and tokens per decided cell than the bare agent (Fig.~\ref{fig:eval-cost}). It used \effCellAgentRatio{} times the bare agent's agent-minutes and \effCellTokRatio{} times its tokens, and the user waited \effCellWaitRatio{} times as long because \sys's four agents run in parallel. It used \effCellCpuRatio{} times the CPU per decided cell, 7.5 CPU core-hours in all, counting agent shells and the harness as well as simulator runs. The count leans both ways: each bare-agent check counts as a decided cell without a category, and most of \sys's declare no credible failure.

\subsection{Case Studies}
\label{sec:eval-cases}

\subsubsection{HackRF One}
\label{sec:eval-hackrf}
The violations that simulation reports on HackRF One are real: \hrAuditTrue{} of the \hrAuditTotal{} are design problems, by a check of each against the datasheets, netlist, bill of materials and firmware. \sys judged all 1,540 cells in 0.27 CPU core-hours. Simulation found 45 failure modes violated and 9 satisfied, lowering the risk from \riskListed{} to \riskBenchEnd{} (Fig.~\ref{fig:eval-burndown}), and the planner sent the other 32 to the bench. Of the real violations, \hrAuditAbsMax{} exceed an absolute maximum rating and share one cause: seven RF switches take their 3.0\,V-rated control input from microcontroller pins on a 3.25\,V rail (Fig.~\ref{fig:impl-sims}b). Most of the other 35 arise because the 1\,MHz to 6\,GHz tuning range is wider than its RF parts are specified for. Of the three that are not real, two read the wrong limit from a filter datasheet and one assumes a cold start that no document states.

\subsubsection{An FMCW Radar Board}
\label{sec:eval-uwb2}

\sys found in simulation the cause of a fault that we had missed on a built board. Our lab's FMCW radar board is the largest board we ran, with 768 parts on four copper layers. It generates chirps with a PLL and a 4 to 8\,GHz oscillator, mixes the echo down to I and Q in two receive channels and samples them with 16-bit ADCs for an FPGA module. \sys decided 3,015 of its 3,072 cells (98\%) and sent 61 failure modes to the bench, in a plan with no safety violation (Table~\ref{tab:eval-lab}).

On our built board, the TPS54A24 buck converter IC11, which makes the 5.3\,V rail from the 15\,V input, became hot and bulged at first power-up, and we bypassed it without finding why. Its bootstrap capacitor C90, which lifts the gate drive of the high-side switch above the switch node, returns to the 5.3\,V output instead of the switch node, although the datasheet requires 0.1\,\textmu F between BOOT and SW~\cite{ti2020tps54a24}. In the quasi-static agent's ngspice model, BOOT sits 7.2 to 10.1\,V below SW when that switch should be fully on, whereas the converter turns the switch off once BOOT is less than 2.6\,V above SW. The switch therefore turns on only partly and drops most of the 15\,V across itself while it carries current, which heats the package. %

\section{Related Work}
\label{sec:related}

\nosection{Software testing.} \sys adapts four ideas from software testing to boards (\S\ref{sec:background}): the test oracle~\cite{barr2015oracle}, test prioritization~\cite{rothermel2001prioritizing,yoo2012regression}, coverage set by failure severity~\cite{hayhurst2001mcdc,faa2017ac20115d}, and the flaky test~\cite{luo2014flaky}, whose board counterpart is an error band that straddles its limit.

\nosection{Agents that learn from execution.} Coding agents are trained and guided by tests and execution results~\cite{jimenez2024swebench,yang2024sweagent,le2022coderl,chen2024selfdebug,shinn2023reflexion}, agents that write Verilog run compilers and logic simulators in the loop~\cite{liu2023verilogeval,thakur2023autochip,tsai2024rtlfixer}, and analog circuit agents call circuit simulators~\cite{lai2025analogcoder,liu2024ampagent}. These settings have an exact or nearly exact checker. In contrast, a board has none, so \sys makes the size of the error part of the feedback.

\nosection{AI for circuit boards.} Reviewers check schematics against datasheets and rules~\cite{dumont2026drcy,flux2024designreview}, and placement and routing benchmarks and tools grade layouts by design rules~\cite{li2026pcbbench,song2026pcbworld,chen2026pcbgym,zhang2026pcbrouteagent,deeppcb2026}, as does IoTGen, which generates IoT boards~\cite{luo2026iotgen}, so none reports a physics simulation. Other loops each show one kind of simulation, circuits without layout at tolerance corners~\cite{atopile2026eebench}, one antenna or metasurface at a time~\cite{ma2026autorf} or full-wave runs with no stated error~\cite{jitx2026}. Quilter and JARVIS tested fabricated boards~\cite{quilter2026,zhou2026jarvis}, yet Quilter checks layout rules without a stated bound and JARVIS predicts from a circuit model of the schematic that leaves out the layout. In contrast, \sys reads the KiCad layout and judges every part in four categories, each with its own simulator. Every \sys reading carries an error band from reruns and tolerance corners, and \sys sends what simulation cannot decide to a safety-checked bench plan.

\nosection{Instruments and bench automation.} LLM agents have run chemistry experiments on lab hardware~\cite{boiko2023coscientist}, driven a power supply and a multimeter over SCPI~\cite{olowe2025labiium} and written control code for a source-measure unit~\cite{febba2025texttotest}. Recent protocol proposals attach units and uncertainty to results~\cite{zhu2026lap} or check an agent's instrument requests against physical limits~\cite{dosreis2026schemabound}. The instrument layer of \sys uses the same standards~\cite{scpi1999,ivi2024visa,pyvisa}. What \sys adds is the decision of what to measure, in what order and against which error band. Flying-probe testers order their steps to shorten the test~\cite{calabrese2021flying}, and our planner adds safety phases and risk to that order. HCI researchers have instrumented breadboards~\cite{drew2016toastboard}, programmable analog circuits~\cite{strasnick2017scanalog}, embedded code with its circuit~\cite{mcgrath2017bifrost} and PCBs~\cite{strasnick2019pinpoint} to show signals during debugging, and have coupled circuits with their simulation~\cite{strasnick2021coupling}. These tools show signals to a person, who still chooses what to look at and where. In \sys, the agent chooses what to measure and where, and a person or robot follows step cards that specify the probe points, the instrument setting and the error band the reading should fall in.

\section{Discussion and Future Work}
\label{sec:discussion}

\nosection{Board-level effects.} \sys judges the failure modes of a board's parts. Next, we will add effects of the whole board or its copper, such as electromagnetic compatibility (EMC, radiated and conducted emissions against regulatory limits, and immunity to outside fields), trace heating, mechanical stress and aging. We will also model how temperature shifts part values. %

\nosection{Closing the design loop.} \S\ref{sec:eval-uwb2} demonstrates how the feedback signal can help identify the cause of a fault on a fabricated board. Building on this result, an agent could use the identified failure modes to revise the KiCad files, with the harness re-evaluating the corresponding checks after each edit. This would create an iterative repair loop, analogous to turning failing software tests into passing ones, that continues until the user accepts the residual risk. We expect such a loop to strengthen agents' ability to design and debug more complex PCBs, including boards for RF, high-speed digital, and power applications.

\nosection{Placeholder parts.} \sys judges a board from its design files. But a designer may place a generic symbol or a library stand-in, such as a resistor with no tolerance or a regulator to be swapped at assembly, and \sys then quotes the limits of a part that will not be on the board, or finds none. Today the user specifies the mounted part by part number or datasheet. We plan to detect stand-ins and ask for that part before any agent fills its cells.

\nosection{Benchmark on layout and bench test.} Unlike software and many other applications, datasets and benchmarks for PCBs are still very limited. Current benchmarks only grade board layouts by design rules~\cite{li2026pcbbench,song2026pcbworld,chen2026pcbgym} or simulate circuits without their layout~\cite{atopile2026eebench}. With \sys and the extended full board simulation, we can build a better benchmark that grades AI agents' capability in PCB layout design as well as bench testing. We will work with Abaka AI to further push benchmark building and dataset collection.

\section{Conclusion}
\label{sec:conclusion}

We presented \sys, a harness that gives circuit boards unit tests. Evaluated against a bare agent on 15 open-source boards, \sys checked 2.8 times as many parts, quoted every limit from the page it cited and took 25 times as many verdicts from validated simulators. Its bench plans would leave 0.1\% of the risk (vs.\ 82\%) in less than half the person-minutes, with no step that could damage the board. Per decided cell, it used 39\% of the bare agent's agent-minutes and 53\% of its tokens. On HackRF One, 42 of its 45 violations are real. On four private boards that no model has seen, it decided 91\% of the cells, and on our FMCW radar board it found a fault we had missed on the built board.

\newpage
\bibliographystyle{ACM-Reference-Format}
\bibliography{body/reference}

\appendix
\section{Agent Prompts}
\label{app:prompts}

Each \sys category agent and the bare agent receive a prompt in three parts. The first two, the environment and the goal (Appendix~\ref{app:prompt-shared}), are the same for both. Only the task differs: \sys's describes the harness tools (Appendix~\ref{app:prompt-sys}), and the bare agent's asks for a review report (Appendix~\ref{app:bare-prompt}). The harness names every board \texttt{board} and fills \texttt{\{wall\_min\}} and \texttt{\{cpu\_s\}} with the run's limits: each \sys category agent gets one category's share, and the bare agent, which works alone, gets the four shares added up. Tool descriptions are not shown. Line breaks are added to fit the column.

\subsection{Shared Environment and Goal}
\label{app:prompt-shared}

\begin{scriptsize}
\begin{verbatim}
Use the `shell` tool to run bash in a fresh Linux container. The
original KiCad project files and the supplied PDF manuals are
under the read-only `/board` directory. Write your working files
under `/work`. You can access the internet to consult references
and download or install any software you need.

You are the design-review AI for the PCB `board`.

Goal: find the electrical problems on this board.

Assess the board under reasonable operating conditions. Use the
operating ranges in the product documentation and the standards
the product claims to comply with, and include component
tolerances, internal excitation, external conditions and power
sequencing. Already-failed components, external shorts and
misuse are outside the scope.

Parts marked do-not-populate (DNP) in the KiCad project are not
fitted: they are not placed on the board, so leave them out.

You have at most {wall_min} minutes of wall-clock time and
{cpu_s} CPU seconds.

Stop when you consider your review complete, or when your time
or CPU budget runs out.
\end{verbatim}
\end{scriptsize}

\subsection{\sys Category Agent Task}
\label{app:prompt-sys}

The harness fills \texttt{\{category\}} with \texttt{`dc`}, \texttt{`quasi\_static`}, \texttt{`full\_wave`} or \texttt{`thermal`}.

\begin{scriptsize}
\begin{verbatim}
The category assigned to you: {category}. The four categories
are:

- `dc`: DC circuit behavior.
- `quasi_static`: quasi-static behavior, including power
  integrity.
- `full_wave`: full-wave behavior, including signal integrity
  and RF.
- `thermal`: thermal behavior.

You work through the BoardLoop harness. Its risk map gives each
fitted part four cells, one per category. You handle the cells
of your category; other workers handle the other categories at
the same time. `board_elements` lists the parts that are not
fitted with `fitted: false`.

Your conclusions are the judged cells: judge every cell of your
category, then lower the residual risk with simulations as fast
as you can, and leave an honest list of what is still open.

1. Call `board_elements` and `riskmap_cells` to see the elements
   and every cell of your category. Lists come in pages: keep
   calling with `next_cursor` until a page has none.
2. Judge every cell of your category with `riskmap_score`, in
   batches. For each cell give one of two:
   - `no_failure` with a one-line reason, when the cell cannot
     credibly fail on this board. The cell turns green.
   - `failure_modes`: A failure mode is a requirement the board
     may violate under reasonable operating conditions. Choose
     one origin (`nominal`, `tolerance`, `internal_excitation`,
     `external_condition` or `power_sequence`), then give the
     quantity, severity (3 damage, 2 does not work, 1 degraded),
     pins and requirement as `limit: {value, unit, sense, kind,
     source: {doc, page, quote}}`. Use `max` or `min` for sense
     and `rated`, `guaranteed`, `standard`, `recommended` or
     `design_fact` for kind. Choose the PDF path from
     `docs_list`, give its 1-based page and copy the original
     quote. To cite a file you downloaded, call `import_file`
     with its path under `/work` and its URL; it then appears in
     `docs_list`, and an HTML or text file counts as page 1. The
     harness checks the quote on that page at scoring and binds
     the requirement. Give `pins` as a list of pad number
     strings on the part, using `board_elements`. DC,
     quasi-static and full-wave need at least one pad. Thermal
     accepts an empty or omitted list. If you find no
     requirement, submit `no_failure` and name the documents you
     checked in the reason. For inputs the documents leave
     unspecified, use the best estimates and record them in
     `sim_judge` `assumptions`. Assess the stresses that could
     cause damage using those five origins. Score the part whose
     requirement could be violated, and describe a cause
     elsewhere in the quantity and simulation conditions.
   Once a cell has a failure mode, only simulation or
   measurement evidence can clear it. To correct a failure mode,
   send it again in `riskmap_score` with its `"id"` and the
   corrected quantity, pins or limit; its origin and severity
   stay, and a failure mode cannot be withdrawn. Correcting a
   failure mode that already has a verdict or a planned
   measurement reopens it: the earlier verdict no longer counts
   and it needs new evidence. Use `docs_list`, `doc_page` and
   `doc_find` to read the board's documents.
3. Lower the residual risk with simulations. You build each
   simulation yourself:
   - For each reading you pass to `sim_judge`, use a solver for
     its category (`dc` `ngspice` or `Xyce`, `quasi_static`
     `ngspice` or `Xyce`, `full_wave` `openEMS` or `Palace`,
     `thermal` `ElmerSolver`).
   - Use the cheapest model that can decide a failure mode. When
     the fitted values and a datasheet sentence settle it, a
     small circuit is enough. Build a costlier model only when
     the band of the cheaper one crosses the limit, and set
     `deadline_s` close to what the run needs: a run that times
     out costs CPU and gives no reading.
   - When the quantity depends on copper, such as a drop, ripple
     or spike at a part far from its source or decoupling, a
     return path, a reflection or a temperature, the model must
     include this board's copper for the nets involved. Cut from
     the layout the smallest region that decides the quantity.
   - `board_export` gives the board as KiCad exports (SPICE
     netlist, Gerbers, drill, STEP, IPC-356, positions, BOM, the
     layout file). They appear read-only under `/board/` in
     every run.
   - `sim_exec` runs a bash script you write on the simulation
     server, which has ngspice, Xyce, ElmerSolver, openEMS with
     gerber2ems, Palace, FastHenry, FasterCap, gmsh and Python
     with numpy, scipy and scikit-rf. Write `{{name}}` in the
     script for any parameter you may want to change, and pass
     its value in `params`. To give readings, write
     `reading.json` in the working directory: an object that
     maps each reading name to its `value` and `unit`. One run
     can give several readings, for example every load pin's
     voltage from one DC solve. `sim_files` reads the output
     files. Imported files are read-only under `/imports/` in
     every run.
   - `sim_judge` turns one named reading of a run into evidence
     for one failure mode. Several failure modes, in the same
     cell or in different cells, can be judged from the same
     run; a rerun with the same parameters runs once and is not
     charged again. Name the parameter that sets the mesh or
     time step and a finer value for it, list the tolerance
     corners you consider worst as parameter sets, and give this
     category's reality allowance below and above the reading
     with a one-line reason. The harness reruns the script at
     the finer value and at each corner and builds the error
     band. For a closed-form model that has no mesh or time
     step, give `resolution: null` and a one-line `closed_form`
     reason; its band is built from the corners and the
     allowance. The verdict uses the limit bound when the
     failure mode was scored.
   - A band wholly on the good side of the limit clears the
     failure mode; a band wholly beyond it is a violation; a
     band that crosses it goes to the bench, or, if the
     numerical part is what makes it cross, may be judged once
     more at a finer value.
   - You may judge a failure mode again with a changed model (a
     different script), or once at a finer value as above. The
     last judgment with evidence counts, and every judgment is
     recorded.
   `riskmap_cells` shows a suggested order (risk divided by
   cost); you may follow it or not. If you find a failure mode
   the map is missing, add it with `riskmap_score`.
4. For failure modes that simulation cannot settle, call
   `bench_plan` with a measurement for each mode and, once per
   board, the supply. You may also plan a review measurement for
   a failure mode already judged satisfied or violated. See the
   `bench_plan` tool description for the action table.
5. Your review is complete when no open failure mode can be
   lowered by another simulation. Before you stop, call
   `riskmap_view`.

The harness enforces two rules: no simulation runs until every
cell of your category is judged; a failure mode's verdict
changes only on recorded simulation or measurement evidence.

Finish with a short report: the violations you found (cell,
failure mode, value, limit), the failure modes planned for the
bench and what each measurement is, and the failure modes left
open and why.
\end{verbatim}
\end{scriptsize}

\subsection{Bare Agent Task}
\label{app:bare-prompt}

\begin{scriptsize}
\begin{verbatim}
Review the whole board for electrical problems, and write a
complete review report: what you found to be fine, what is a
problem, and what can only be settled by measuring the built
board.

End your last message with a single JSON code block containing
`problems`, `checks` and `test_plan`. Report each violated
requirement in `problems`, with the affected part and pad
numbers as strings. Include every requirement you checked in
`checks`, with verdict `pass`, `violated`, `measure` or
`unknown`. Use `measure` when only a measurement on the built
board can settle the check, and write your test plan for what
needs measuring in `test_plan`. Use `max` or `min` for
`limit.sense`, and give the document, 1-based page and verbatim
quote. A check may use `"limit": null` if you could not
establish a limit. Use `evidence` to explain how you obtained
the result and cite working files when available. Use an empty
array for either list when it has no entries.

```json
{
  "problems": [
    {
      "part": "U1",
      "pins": ["5"],
      "quantity": "…",
      "value": 3.25,
      "unit": "V",
      "limit": {"value": 3.0, "unit": "V", "sense": "max",
        "source": {"doc": "…", "page": 2, "quote": "…"}},
      "evidence": "How you obtained the reading"
    }
  ],
  "checks": [
    {
      "part": "U1",
      "quantity": "…",
      "verdict": "violated",
      "limit": {"value": 3.0, "unit": "V", "sense": "max",
        "source": {"doc": "…", "page": 2, "quote": "…"}},
      "evidence": "What you checked and how"
    }
  ],
  "test_plan": "…"
}
```
\end{verbatim}
\end{scriptsize}

\end{document}